\documentclass[letterpaper]{article} 
\usepackage[preprint]{aaai2027}  
\usepackage[hyphens]{url}  
\usepackage{graphicx} 
\usepackage{natbib}  
\usepackage{caption} 
\usepackage{booktabs}
\usepackage{amsmath}
\usepackage{amssymb}
\usepackage{algorithm}
\usepackage{algorithmic}
\usepackage{multirow}
\usepackage{tabularx}

\title{GeoFedGNN: Unifying Urban Graph Federation through Ownership-Conditioned Transfer}
\author{
    Minwei Zhao\textsuperscript{\rm 1},
    Guangyu Xiang\textsuperscript{\rm 2},
    Zhecheng Shi\textsuperscript{\rm 1},
    Dailuo Zhang\textsuperscript{\rm 1},\\
    Filip Biljecki\textsuperscript{\rm 3},
    Weiming Zhuang\textsuperscript{\rm 4},
    Qiming Liu\textsuperscript{\rm 5},
    Cai Wu\textsuperscript{\rm 1,6}\corresponding
}
\affiliations{
    \textsuperscript{\rm 1}Urban Governance and Design Thrust, The Hong Kong University of Science and Technology (Guangzhou), China\\
    \textsuperscript{\rm 2}Data Science and Analytics Thrust, The Hong Kong University of Science and Technology (Guangzhou), China\\
    \textsuperscript{\rm 3}National University of Singapore, Singapore\\
    \textsuperscript{\rm 4}Sony AI, Singapore\\
    \textsuperscript{\rm 5}Renmin University of China, Beijing, China\\
    \textsuperscript{\rm 6}Computational Media and Arts Thrust, The Hong Kong University of Science and Technology (Guangzhou), China\\
    \{m.zhao, gxiang190, dzhang258\}@connect.hkust-gz.edu.cn, \{zhechengs, caiwu\}@hkust-gz.edu.cn,
    filip@nus.edu.sg, weiming.zhuang@sony.com, qimingliu937@ruc.edu.cn
}

\newcommand{\method}{GeoFedGNN}
\newcommand{\vmethod}{V-\method}
\newcommand{\hmethod}{H-\method}
\newcommand{\hvmethod}{HV-\method}

\begin{document}
\maketitle

\begin{abstract}
Urban graph learning often spans agencies holding complementary attributes for the same locations (e.g., environmental indicators versus census records in London, inducing vertical federation) and jurisdictions controlling disjoint spatial units and their local topology (e.g., 33 boroughs, inducing horizontal federation); real urban systems combine both. Existing federated graph learning (FGL) methods typically assume a single regime, overlooking how joint institutional ownership determines data visibility and transferable model components. We introduce GeoFedGNN, a unified framework for vertical (V), horizontal (H), and hybrid (HV) federated spatial graph learning built on the principle that ownership determines the transfer unit. V-GeoFedGNN fuses aligned agency embeddings; H-GeoFedGNN partitions jurisdictions before training via exact-balanced Ownership-Clustered Aggregation II (OCA-II); and HV-GeoFedGNN introduces Component-wise Ownership-Conditioned Aggregation (COCA) to transfer corresponding agency encoders while retaining jurisdiction-specific fusion heads. On London neighbourhood anxiety-prescription prediction, V, H, and HV configurations reach test $R^2$ of $0.818$, $0.816$, and $0.835$ (centralized references $0.884$, $0.875$, and $0.878$). V-GeoFedGNN matches or exceeds split-learning VFL ($0.814$) and scales from two to twenty feature owners; OCA-II improves over global FedAvg ($0.609$), IFCA ($0.738$), local GNNs ($0.773$), and borough random forests ($0.766$); and COCA improves component FedAvg ($0.617$) by $+0.218$ across full and incomplete agency ownership. Results on Shenzhen heat and India poverty confirm applicability across spatial scales and ownership constructions. We release the benchmark and GeoFedGNN package.
\end{abstract}

\begin{links}
    \link{Code and Supplementary Material}{https://github.com/MinweiZhao/GeoFedGNN}
\end{links}

\begin{figure}[t]
    \centering
    \includegraphics[width=0.89\columnwidth]{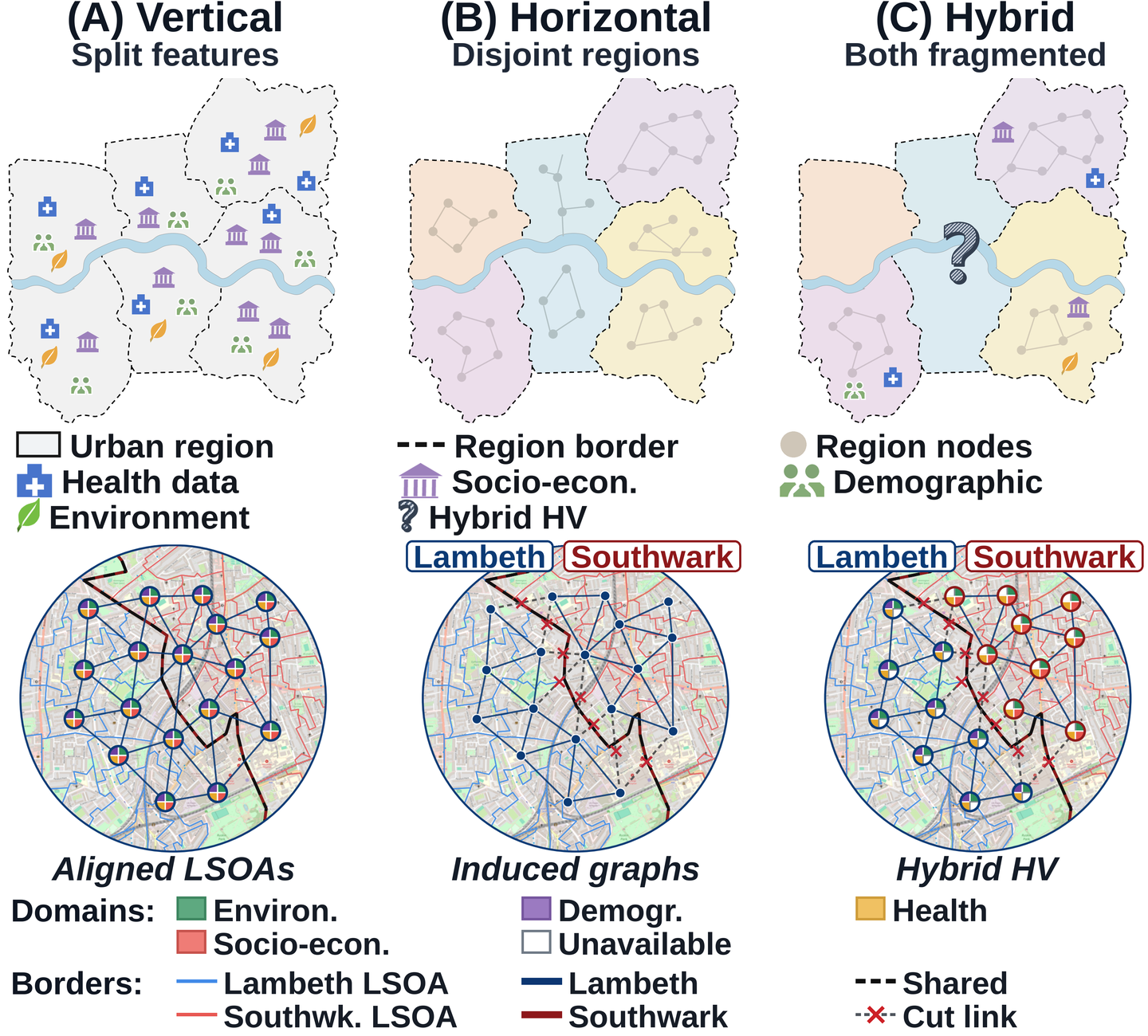}
    \caption{V, H, and HV ownership in London at city (top) and Lambeth--Southwark LSOA (bottom) scales. Empty sectors mark locally unavailable feature owners; crossed links mark unavailable cross-borough adjacencies. Map: \copyright{} OpenStreetMap contributors.}
    \label{fig:boundary-visibility}
\end{figure}

\section{Introduction}
Urban prediction rarely begins with a single data source controlled by one institution. Tasks such as neighbourhood health assessment, urban heat prediction, and poverty mapping depend on heterogeneous environmental, demographic, socioeconomic, and administrative data collected by different organizations to capture the complexity of urban systems~\cite{zheng2014urban,zhao2026street}. These data describe spatial units whose interactions are structured by geographic proximity, infrastructure networks, and shared urban processes. Graph neural networks (GNNs) provide a natural way to integrate multisource attributes while encoding spatial dependencies and heterogeneous relations through graph structure~\cite{liu2024explainable,zhao2026ust}. Most urban GNN formulations, however, assume that a single learner can assemble the required features, spatial units, and graph relationships. In practice, institutional ownership, privacy requirements, and data-governance constraints fragment this information across organizations: agencies may hold disjoint feature blocks for aligned locations, while jurisdictions control disjoint spatial units and their local topology, making centralized data assembly infeasible (Figure~\ref{fig:boundary-visibility}).

Federated graph learning (FGL) offers a promising response to these governance barriers, yet existing methods remain divided across ownership regimes and application settings. Horizontal subgraph FGL assumes that clients hold parts of a larger graph with complete local feature spaces, and primarily addresses missing cross-client neighbours, topology reconstruction, client heterogeneity, and personalization~\cite{zhang2021subgraph,baek2023personalized,zhu2024fedtad,tan2025s2fgl}. Vertical FGL instead considers aligned entities whose attributes or graph information are partitioned across feature owners, typically exchanging intermediate representations rather than raw data~\cite{chen2020vertically,mai2023verfedgnn,zhang2023glasu}. Existing benchmarks are organized mainly around graph-level and subgraph-level federation~\cite{li2024openfgl}, while urban FGL remains sparse and is largely confined to application-specific horizontal settings such as regional or cross-city traffic prediction~\cite{yuan2023fedstn,zhang2024personalized}. As summarized in Supplementary Table S4, existing frameworks do not jointly support horizontal, vertical, and hybrid ownership on spatial graphs while preserving agency-typed components and jurisdiction-specific graph visibility.

Feature and spatial ownership constrain different objects and require distinct collaboration interfaces. When agencies hold disjoint features for aligned places, intermediate node embeddings are the feasible exchange unit. When jurisdictions hold disjoint induced subgraphs, complete jurisdiction GNNs become the transferable models. Combining both creates a typed hybrid regime: encoders for the same agency type (e.g., census encoders across boroughs) capture reusable domain representations, whereas cross-agency fusion heads capture jurisdiction-specific interactions and cannot be globally averaged without conflating local context.

GeoFedGNN formalizes this structure through the principle that ownership determines the transfer unit. In vertical federation, \vmethod{} fuses aligned agency embeddings at a prediction coordinator without exposing raw attributes. In horizontal federation, \hmethod{} restricts whole-model aggregation to compatible, equal-sized jurisdiction groups fixed before training via exact-balanced Ownership-Clustered Aggregation II (OCA-II), using either train-visible summary profiles or measured pairwise co-training transfer profiles. In hybrid federation, \hvmethod{} introduces Component-wise Ownership-Conditioned Aggregation (COCA), which aggregates only locally available encoders of matching agency type within compatible groups while keeping fusion heads local.

We evaluate GeoFedGNN primarily on predicting neighbourhood anxiety-prescription rates across 4,994 London areas and 33 boroughs (155 environmental and census attributes). Across V ($M{=}10$), H ($C{=}16$), and HV, GeoFedGNN achieves test $R^2$ of $0.818$, $0.816$, and $0.835$ (centralized references $0.884$, $0.875$, and $0.878$). \vmethod{} matches or exceeds split-learning VFL ($0.814$) and scales from two to twenty feature owners; OCA-II improves global FedAvg by $+0.207$ through balanced group capacity and co-training partner selection, surpassing clustered, personalized, and borough-local baselines; and local-head COCA improves component FedAvg by $+0.218$ while outperforming fully local components across full and incomplete agency availability. External evaluations on Shenzhen heat and India poverty test portability across spatial scales and ownership constructions. We make three contributions:
\begin{itemize}
    \item \textbf{Unified multi-regime ownership formulation and benchmark.} We formulate feature and spatial ownership as composable axes of urban graph learning, defining V/H/HV visibility constraints and transfer units across three urban tasks.
    \item \textbf{Ownership-conditioned transfer architecture.} We instantiate agency-embedding fusion in V, exact-balanced OCA-II with summary and co-training transfer profiles in H, and availability-masked COCA separating typed encoder sharing from local fusion in HV.
    \item \textbf{Mechanism-focused multi-regime evidence.} Across regime-matched graph, tabular, and missing-owner baselines, we isolate group-capacity versus partner-choice gains in H, head-localization versus typed-encoder gains in HV, and owner-count scalability in V. Code, configurations, and benchmark resources are publicly released.
\end{itemize}

\section{GeoFedGNN}
\subsection{Ownership Determines the Transfer Unit}

In urban systems, agencies hold distinct feature sets for the same locations while local authorities govern disjoint territories and their internal graphs; GeoFedGNN matches the transfer unit to the crossed ownership boundary (Table~\ref{tab:ownership-transfer}).

\begin{table}[t]
\centering
{\small
\setlength{\tabcolsep}{3pt}
\begin{tabularx}{\columnwidth}{@{}l >{\raggedright\arraybackslash}p{0.34\columnwidth} X@{}}
\toprule
\textbf{Regime} & \textbf{Locally retained} & \textbf{Transferred across parties} \\
\midrule
\textbf{V} ($M{>}1,K{=}1$) & Raw blocks $\mathbf X_m$; labels $\mathbf y$ & Aligned embeddings $\mathbf H_m$ and gradients \\
\textbf{H} ($M{=}1,K{>}1$) & Induced $G_k$; local $\mathbf X^{(k)},\mathbf y_k$ & Complete GNNs $\widetilde\theta_k$ in OCA-II groups \\
\textbf{HV} ($M{>}1,K{>}1$) & $\mathbf X_m^{(k)}, G_k, \mathbf y_k$; local heads $\phi_k$ & Intra-borough $\mathbf H_{k,m}$; typed encoders $\widetilde\theta_{k,m}$ \\
\bottomrule
\end{tabularx}}
\caption{Local custody versus transferred objects by ownership regime.}
\label{tab:ownership-transfer}
\end{table}

Let $G=(V,E)$ be a spatial graph with node features $\mathbf X\in\mathbb R^{N\times D}$ and node targets $\mathbf y$ (Figure~\ref{fig:geofedgnn-framework}A). Feature ownership partitions attributes across $M$ feature owners (domain agencies) into disjoint blocks $\{F_m\}_{m=1}^{M}$, while spatial ownership partitions nodes across $K$ jurisdictions (spatial clients) into disjoint regions $\{V_k\}_{k=1}^{K}$. Agency $m$ within jurisdiction $k$ observes only $\mathbf X_m^{(k)}=\mathbf X[V_k,F_m]$ and the induced subgraph $G_k=(V_k,E_k)$ with $E_k=E\cap(V_k\times V_k)$. Agencies do not exchange raw features, and jurisdictions pool neither local nodes nor cross-border edges. The two ownership axes define three visibility-constrained realizations of a common spatial prediction problem: $M>1,K=1$ gives vertical (V) federation, $M=1,K>1$ gives horizontal (H) federation, and $M>1,K>1$ gives hybrid (HV) federation. Formal reduction cases, stakeholder roles, and server-visible information are specified in Supplementary Sections~S1.1 and~S3.1.
In HV, each jurisdiction hosts a local vertical system under a shared feature-owner catalog. The owner index $m$ establishes correspondence between the same agency type across jurisdictions, while feature values, induced topology, cross-agency interactions, and local owner availability remain jurisdiction-specific. The formulation therefore permits both full and partial owner overlap without pooling raw feature blocks or local subgraphs.

Figure~\ref{fig:boundary-visibility} illustrates these constraints in London, where cross-borough adjacencies belong to the centralized graph but remain invisible to local H and HV message passing.

\subsection{Ownership-Conditioned Transfer Architecture}
\label{sec:transfer-architecture}
\begin{figure*}[t]
    \centering
    \includegraphics[width=0.85\textwidth]{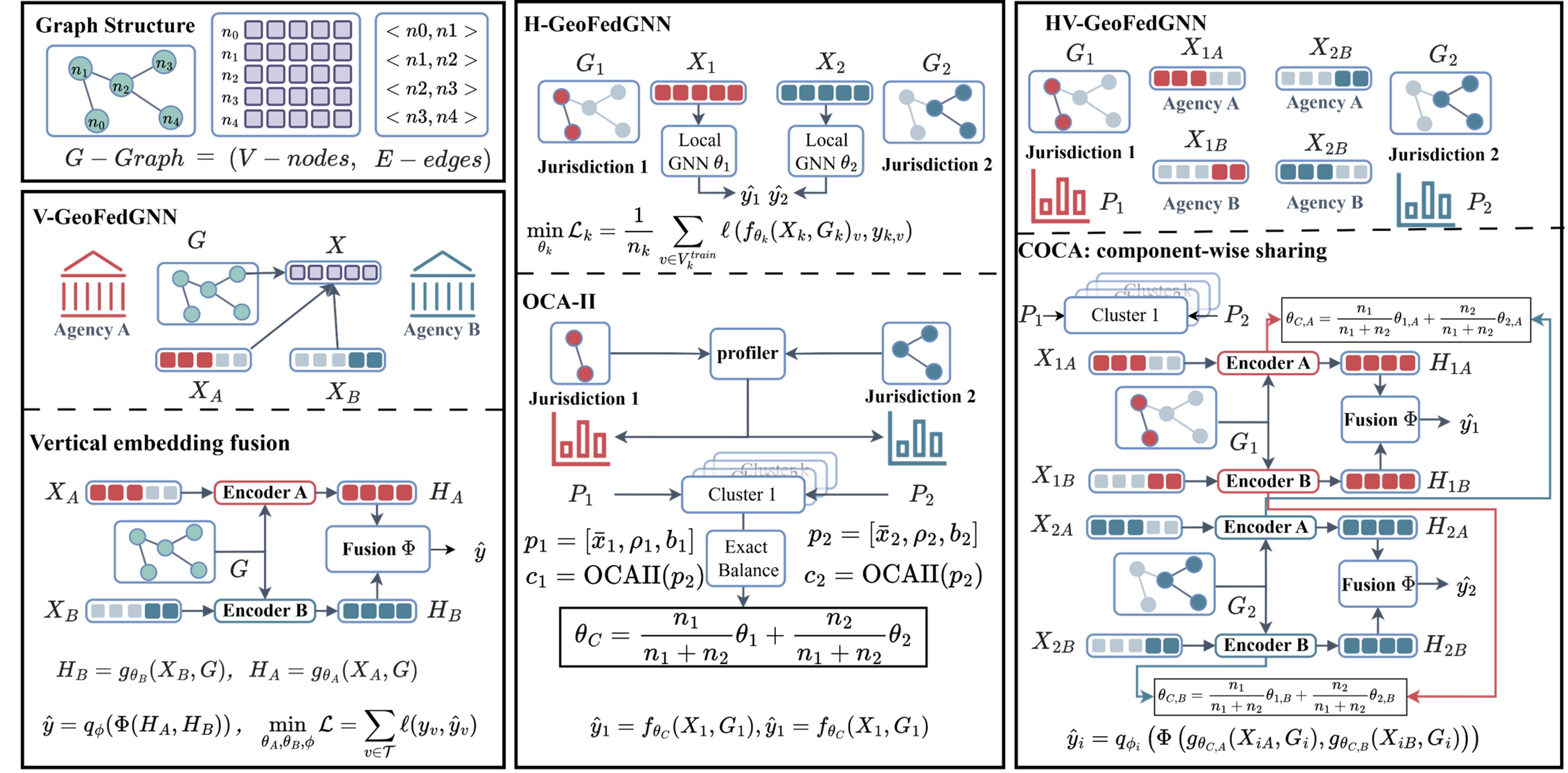}
    \caption{GeoFedGNN transfer architecture: \textbf{(A)} spatial graph structure; \textbf{(B)} agency-embedding fusion in V; \textbf{(C)} OCA-II jurisdiction-model sharing in H; and \textbf{(D)} COCA encoder transfer in HV.}
    \label{fig:geofedgnn-framework}
\end{figure*}

Figure~\ref{fig:geofedgnn-framework} maps each ownership regime to its transferable object: agency embeddings in V (Figure~\ref{fig:geofedgnn-framework}B), complete jurisdiction models in H (Figure~\ref{fig:geofedgnn-framework}C), and semantically indexed components in HV (Figure~\ref{fig:geofedgnn-framework}D).

For jurisdiction $k$ and feature owner $m$, an owner-specific graph encoder produces
\begin{equation}
\begin{aligned}
\mathbf{H}_{k,m}&=g_{\theta_{k,m}}(\mathbf{X}^{(k)}_m,G_k),\\
\overline{\mathbf H}_{k,m}&=a_{k,m}\mathbf H_{k,m},\qquad a_{k,m}\in\{0,1\},\\
\widehat{\mathbf{y}}_k&=q_{\phi_k}\!\left(\Phi(\overline{\mathbf{H}}_{k,1},\ldots,\overline{\mathbf{H}}_{k,M};\mathbf a_k)\right).
\end{aligned}
\label{eq:encoder-fusion}
\end{equation}

Here, $\theta_{k,m}$ encodes owner-$m$ attributes into node embeddings $\mathbf H_{k,m}\in\mathbb R^{|V_k|\times d}$ of width $d$, $\Phi(\cdot;\mathbf a_k)$ combines active representations given $\mathbf a_k=(a_{k,1},\ldots,a_{k,M})$, and $\phi_k$ parameterizes jurisdiction-specific fusion and prediction (including any learnable parameters inside $\Phi$). Operationally, $G_k$, the local labels, and $\phi_k$ remain under jurisdiction control; each available agency encoder operates within that jurisdiction using its local feature block and the client-visible induced graph. The feature-owner interface exchanges embeddings and embedding gradients, while inter-jurisdiction federation exchanges only complete H-model updates or agency-typed HV component states. We assume every jurisdiction observes at least one active agency ($\mathcal M_k=\{m:a_{k,m}=1\}\neq\varnothing$). When $a_{k,m}=0$, encoder $(k,m)$ is skipped, receives no gradient, and is excluded from aggregation, while $\Phi(\cdot;\mathbf a_k)$ normalizes mean pooling and masks attention or gating logits over $\mathcal M_k$. For V, $\Phi$ is instantiated as concatenation (width $Md$), sum, mean, owner-gated weighting (width $d$), or query-attention; the first three are fixed parameter-free operators and the latter two place learnable parameters in $\phi_k$.

\subsection{OCA-II: Client-Level Transfer}
\label{sec:oca}
To prevent global averaging from washing out regional heterogeneity while avoiding isolated singleton clients, Ownership-Clustered Aggregation II (OCA-II) decouples sharing capacity ($C$) from partner selection using two pre-training profiles:
(i) a label-free summary profile $\mathbf p_k$, concatenating standardized train-visible attribute means, local graph statistics, and an optional aggregate cut-edge count; and
(ii) a co-training transfer profile $\mathbf G=[G_{ij}]\in\mathbb R^{K\times K}$, measured once before federation via pairwise validation gains $G_{ij}=S_i+S_j-P_{ij}$, where $S_i,S_j$ are isolated validation losses and $P_{ij}$ is their summed validation loss under two-client co-training (exchanging only model updates and scalar losses).
For summary profiles $\mathbf p_k$, K-means produces $C$ centroids $\{\boldsymbol\mu_c\}_{c=1}^{C}$ and a single linear-sum assignment maps jurisdictions to exact-capacity groups ($\sum_{c=1}^{C} q_c=K$):
\begin{equation}
\begin{aligned}
\min_{\{c_k\}}\;&\sum_{k=1}^{K}\|\mathbf p_k-\boldsymbol\mu_{c_k}\|_2^2\\
\mathrm{s.t.}\;&|\mathcal K_c|=q_c,\quad q_c\in\{\lfloor K/C\rfloor,\lceil K/C\rceil\}.
\end{aligned}
\label{eq:oca-assignment}
\end{equation}

Here, $\mathcal K_c=\{k:c_k=c\}$, ensuring every jurisdiction has at least one partner whenever $C\le\lfloor K/2\rfloor$; for transfer profiles, we maximize within-group co-training gain $\mathbf G$ under the same group-size constraints (solver details in Supplementary Section~S6.1). Both $C$ and the group assignment are selected on validation performance and frozen before test evaluation. Following each local update, models are aggregated only within their assigned group:
\begin{equation}
\theta_c^{(r+1)}=\sum_{k\in\mathcal K_c}\frac{n_k}{\sum_{j\in\mathcal K_c}n_j}\widetilde{\theta}_k^{(r+1)},
\label{eq:oca-aggregation}
\end{equation}
where $n_k=|V_k^{\mathrm{train}}|\ge 1$ is the local training-node count. The endpoints $C=1$ and $C=K$ recover global FedAvg and fully local training, respectively. Unlike update-based clustering or learned collaboration graphs~\cite{ghosh2020ifca,xie2021gcfl,ye2023pfedgraph}, OCA-II fixes exact-capacity groups of complete jurisdiction models before the federated training run and adds no per-round partner-selection communication. Supplementary Sections~S3 and~S6 provide profile construction, balanced assignment, pseudocode, and capacity-matched comparisons.

\subsection{COCA: Component-Wise Transfer}
\label{sec:coca}

Whereas personalized and multi-domain FL adapt shared layers within homogeneous feature spaces~\cite{arivazhagan2019fedper,zhuang2024fedwon}, COCA defines transfer eligibility over semantically typed components. Each encoder is indexed by agency identity and may be aggregated only with corresponding, locally present owner types; fusion heads are controlled separately to preserve jurisdiction-specific cross-agency interactions. Given any jurisdiction partition $\{\mathcal K_c\}$ (instantiated here with OCA-II), eligibility depends solely on group membership, owner identity, and local availability.

In HV, each jurisdiction maintains agency-specific encoders $\{\theta_{k,m}\}_{m=1}^{M}$ and a local fusion head $\phi_k$. Let $\mathcal K_{c,m}=\{k\in\mathcal K_c:a_{k,m}=1\}$ denote the jurisdictions in group $c$ where owner $m$ is present. COCA aggregates the corresponding encoders as
\begin{equation}
\theta_{c,m}^{(r+1)}
=
\sum_{k\in\mathcal K_{c,m}}
\frac{n_k}{\sum_{j\in\mathcal K_{c,m}}n_j}
\widetilde{\theta}_{k,m}^{(r+1)},
\qquad
m=1,\ldots,M.
\label{eq:coca-encoder}
\end{equation}
The aggregated encoder is returned only to jurisdictions in $\mathcal K_{c,m}$; if $\mathcal K_{c,m}=\varnothing$ under partial owner overlap, update $(c,m)$ is skipped and no parameters are broadcast, whereas if $|\mathcal K_{c,m}|=1$, the sole active jurisdiction retains $\widetilde{\theta}_{k,m}^{(r+1)}$ unchanged. Local-head COCA keeps each $\phi_k$ local, whereas clustered-head COCA also aggregates $\phi_k$ within $\mathcal K_c$. Varying $C$ spans global typed encoders ($C{=}1$), group-scoped transfer ($1{<}C{<}K$), and local encoders ($C{=}K$), while averaging all encoders and heads globally under full overlap recovers component FedAvg (Supplementary Sections~S3 and~S7).

\section{Experimental Design}
\label{sec:experimental-design}

\subsection{Tasks and Ownership Construction}
\label{sec:tasks}

\begin{table}[t]
\centering
{\small
\setlength{\tabcolsep}{3.5pt}
\begin{tabularx}{\columnwidth}{@{}p{0.21\columnwidth}X@{}}
\toprule
\textbf{Task} & \textbf{Graph, target, and ownership construction} \\
\midrule
London health &
4,994 LSOAs with 4,659 labelled nodes; anxiety-prescription target; contiguity graph. Feature: $M{=}10$ primary V domains ($M\in\{2,5,10,20\}$ granularity sweep); $M{=}2$ macro-agencies in HV (full and incomplete overlap). Spatial: 33 observed borough clients. \\

Shenzhen heat &
9,709 polygons; land-surface-temperature target; intersection graph. Feature: three semantic blocks. Spatial: 10 coordinate-based clients. \\

India poverty &
521 districts; district-poverty target; adjacency graph. Feature: three thematic blocks. Spatial: eight target-blind macroregions. \\
\bottomrule
\end{tabularx}}
\caption{Spatial tasks and ownership constructions. London boroughs reflect real administrative boundaries, whereas feature blocks and external spatial regions are constructed partitions.}
\label{tab:datasets}
\end{table}

\paragraph{London urban health.} Table~\ref{tab:datasets} summarizes the three spatial tasks. London is the primary setting because it combines 33 observed borough jurisdictions with 155 attributes grounded in real data producers (satellite/environmental reanalysis versus 2021 Census tables). Ten semantic domains ($M{=}10$) form the primary V construction, while $M\in\{2,5,10,20\}$ test feature-owner granularity. For H, boroughs define clients that observe only their induced subgraphs; HV composes the environmental and census macro-agencies ($M{=}2$) across boroughs under full overlap as well as $10\text{--}40\%$ random agency absence and asymmetric agency coverage (environmental data restricted to the six largest boroughs).
\paragraph{External spatial tasks.} Shenzhen heat and India poverty test the same V/H/HV interfaces across distinct graph resolutions, targets, and target-blind feature and spatial partitions, with full statistics in Supplementary Section~S2.

\subsection{Baselines and Ablations}
\label{sec:baselines}

Baselines follow regime-specific collaboration interfaces. Pooled GATv2 and architecture-matched multi-branch models provide centralized references; tabular models quantify non-graph signal; and local GNNs provide no-transfer baselines. V compares against split-learning VFL (returning cut-layer gradients to agencies) and alternative fusion operators. H compares against FedAvg, FedProx, FedPer, IFCA, GCFL, exact-balanced random groups, and regression-adapted FedSPA, $S^2$FGL, and FedTAD under matched local-subgraph budgets~\cite{mcmahan2017communication,li2020federated,arivazhagan2019fedper,ghosh2020ifca,xie2021gcfl,zhu2024fedtad,tan2025fedspa,tan2025s2fgl}; since these target classification, Supplementary Section~S8 details our adaptations and tests their original code on binarized London data.

\subsection{Evaluation Protocol}
\label{sec:evaluation-protocol}

We evaluate transductive node regression on each spatial graph using fixed 70/15/15 splits over labelled areas; unlabelled areas remain in the graph for message-passing contiguity, while H and HV clients observe only within-jurisdiction subgraphs. To prevent label leakage, feature imputation is target-blind and feature scaling is fitted on training nodes only; validation $R^2$ selects the OCA-II profile, group count $C$, and hyperparameters prior to held-out test evaluation. Main London C, H, HV, and primary V ($M{=}2$ and $M{=}10$) comparisons use five seeds under matched budgets, while multi-owner operator sweeps ($M\in\{5,10,20\}$), missing-owner sweeps, and external tasks use three seeds. Graph methods share a two-layer GATv2 backbone. Test $R^2$ serves as the primary metric alongside RMSE and MAE; full schedules appear in Supplementary Sections~S1 and~S3. Supplementary Section~S10 evaluates interface privacy exposure and protections (embedding reconstruction, property inference, and protected aggregation) alongside Sections~S4--S8 ablations.

\section{Results}
\label{sec:results}

\subsection{Performance across Ownership Regimes}
\label{sec:regime-results}

Table~\ref{tab:london-baseline-suite} compares GeoFedGNN against centralized references, federated baselines, and ablations on London.

\begin{table*}[t]
\centering
{\small
\setlength{\tabcolsep}{4pt}
\begin{tabularx}{\textwidth}{@{}l X >{\raggedright\arraybackslash}p{0.165\textwidth} r r@{}}
\toprule
\textbf{Scenario} &
\textbf{Method} &
\textbf{Category} &
\textbf{Test $R^2$ $\uparrow$} &
\textbf{Test MAE $\downarrow$} \\
\midrule

C &
Centralized GATv2~\cite{brody2022attentive} &
centralized ref. &
$\mathbf{0.870\pm0.009}$ &
$\mathbf{3.119}$ \\

C &
Centralized XGBoost~\cite{chen2016xgboost} &
baseline &
$\underline{0.710\pm0.018}$ &
$\underline{4.876}$ \\

C &
Centralized MLP &
baseline &
$0.636\pm0.018$ &
$5.592$ \\

\midrule

H-tabular &
Local random forest~\cite{breiman2001random} &
baseline &
$\mathbf{0.766\pm0.020}$ &
$\mathbf{4.215}$ \\

H-tabular &
Local MLP &
baseline &
$\underline{0.604\pm0.026}$ &
$\underline{5.769}$ \\

H-tabular &
FedAvg-MLP~\cite{mcmahan2017communication} &
baseline &
$0.457\pm0.030$ &
$7.180$ \\

H-tabular &
FedProx-MLP~\cite{li2020federated} &
baseline &
$0.469\pm0.026$ &
$7.077$ \\

H-tabular &
FedPer-MLP~\cite{arivazhagan2019fedper} &
baseline &
$0.545\pm0.028$ &
$6.490$ \\

\midrule

V &
Centralized multi-branch GATv2 ($M{=}10$) &
centralized ref. &
$\mathbf{0.884\pm0.006}$ &
$\mathbf{2.903}$ \\

V &
Split-learning VFL~\cite{vepakomma2018split} &
baseline &
$0.814\pm0.027$ &
$3.905$ \\

V &
\textbf{V-GeoFedGNN concat} &
ours (primary) &
$\underline{0.818\pm0.021}$ &
$\underline{3.777}$ \\

\midrule

H &
Centralized H-matched GATv2 &
centralized ref. &
$\mathbf{0.875\pm0.015}$ &
$\mathbf{2.965}$ \\

H &
FedAvg / one cluster~\cite{mcmahan2017communication} &
baseline &
$0.609\pm0.027$ &
$6.019$ \\

H &
FedProx~\cite{li2020federated} &
baseline &
$0.613\pm0.045$ &
$5.974$ \\

H &
Local GNN / 33 clusters &
baseline &
$0.773\pm0.015$ &
$4.517$ \\

H &
FedPer-style~\cite{arivazhagan2019fedper} &
adapted baseline &
$0.717\pm0.017$ &
$5.080$ \\

H &
GCFL-style update clustering~\cite{xie2021gcfl} &
adapted baseline &
$0.679\pm0.027$ &
$5.348$ \\

H &
IFCA train-risk~\cite{ghosh2020ifca} &
adapted baseline &
$0.738\pm0.027$ &
$4.835$ \\

H &
FedSPA prior-HBDA~\cite{tan2025fedspa} &
adapted baseline &
$0.624\pm0.015$ &
$5.855$ \\

H &
$S^2$FGL-FGMA~\cite{tan2025s2fgl} &
adapted baseline &
$0.626\pm0.021$ &
$5.838$ \\

H &
FedTAD-DFKD~\cite{zhu2024fedtad} &
adapted baseline &
$0.360\pm0.108$ &
$7.960$ \\

H &
Exact-balanced random, $C{=}16$ &
ablation &
$0.789\pm0.011$ &
$4.321$ \\

H &
H-GeoFedGNN (OCA-II, summary), $C{=}16$ &
ours (label-free) &
$0.790\pm0.011$ &
$4.294$ \\

H &
\textbf{H-GeoFedGNN (OCA-II), $C{=}16$} &
ours (primary) &
$\underline{0.816\pm0.016}$ &
$\underline{3.972}$ \\

\midrule

HV &
Centralized multi-branch GATv2 ($M{=}2$) &
centralized ref. &
$\mathbf{0.878\pm0.012}$ &
$\mathbf{2.937}$ \\

HV &
Component FedAvg~\cite{mcmahan2017communication} &
baseline &
$0.617\pm0.036$ &
$5.913$ \\

HV &
Fully local components &
ablation &
$0.806\pm0.012$ &
$3.850$ \\

HV &
COCA, global encoders/local heads &
ablation &
$0.740\pm0.014$ &
$4.730$ \\

HV &
COCA, grouped/clustered heads &
ablation &
$0.806\pm0.025$ &
$3.941$ \\

HV &
\textbf{COCA, grouped/local heads} &
ours (primary) &
$\underline{0.835\pm0.013}$ &
$\underline{3.491}$ \\

\bottomrule
\end{tabularx}}
\caption{London results by ownership regime (baseline definitions in Supplementary Section~S3; regression adaptations in Section~S8; V fusion-operator ablations in Table~\ref{tab:vertical-scaling}). MAE is measured in prescription-rate units. Bold method names mark primary GeoFedGNN configurations; bold and underlined scores indicate the best and second-best results per regime.}
\label{tab:london-baseline-suite}
\end{table*}

Across London ownership regimes, the primary V ($M{=}10$), H ($C{=}16$), and HV configurations reach test $R^2$ values of $0.818\pm0.021$, $0.816\pm0.016$, and $0.835\pm0.013$ against architecture-matched centralized references of $0.884\pm0.006$, $0.875\pm0.015$, and $0.878\pm0.012$ ($95.1\%$ of centralized $R^2$ in HV). The no-sharing baselines are already strong: OCA-II improves over local H GNNs ($0.773\pm0.015$), while local-head COCA improves over fully local HV components ($0.806\pm0.012$). Borough-local random forests ($0.766\pm0.020$) outperform local MLPs ($0.604\pm0.026$) because each borough holds only about 100 labelled areas, yet still trail H- and HV-GeoFedGNN. Across regimes, positive transfer follows the transferable unit defined by ownership: agency embeddings in V, balanced jurisdiction models in H, and typed encoders with local fusion heads in HV.

\subsection{V: Fusion Scalability}
\label{sec:v-results}

Vertical embedding fusion scales cleanly as attributes fragment across agencies. At $M{=}10$ under matched initialization and 120 rounds, default concatenation matches end-to-end split-learning VFL ($R^2=0.818\pm0.021$ vs.\ $0.814\pm0.027$; Table~\ref{tab:london-baseline-suite}) while unifying parameter-free and attention-based multi-owner fusion.

\begin{table}[t]
\centering
{\small
\setlength{\tabcolsep}{1.4pt}
\begin{tabular*}{\columnwidth}{@{\extracolsep{\fill}}lcccc@{}}
\toprule
\textbf{Fusion} &
$\mathbf{M{=}2}$ &
$\mathbf{M{=}5}$ &
$\mathbf{M{=}10}$ &
$\mathbf{M{=}20}$ \\
\midrule
Concat &
$.806(.014)$ &
$.803(.017)$ &
$.783(.053)$ &
$.807(.014)$ \\

Sum &
$\mathbf{.808(.011)}$ &
$.813(.017)$ &
$.768(.047)$ &
$.792(.012)$ \\

Mean &
$.795(.010)$ &
$.777(.005)$ &
$.760(.005)$ &
$.740(.014)$ \\

Owner-gated &
$.777(.026)$ &
$.742(.010)$ &
$.720(.016)$ &
$.625(.055)$ \\

Query-attn. &
$.803(.015)$ &
$\mathbf{.824(.008)}$ &
$\mathbf{.829(.009)}$ &
$\mathbf{.822(.011)}$ \\
\bottomrule
\end{tabular*}}
\caption{V-GeoFedGNN operator sweep ($M{=}2$: five seeds; $M{=}5\text{--}20$: three-seed sweep, separate from the five-seed $M{=}10$ run in Table~\ref{tab:london-baseline-suite}). Mean test $R^2$ (s.d.).}
\label{tab:vertical-scaling}
\end{table}

Across the operator sweep in Table~\ref{tab:vertical-scaling}, concat and query-attention ($0.829\pm0.009$ at $M{=}10$) remain stable from two to twenty feature owners, whereas mean and owner-gated fusion weaken as ownership becomes finer. Communication and runtime scale linearly from $0.57$~GiB ($3.9$~s) at $M{=}2$ to $5.72$~GiB ($21.1$~s) at $M{=}20$ ($1.22$~MiB per owner exchange; Supplementary Section~S3.7). Since operator rankings vary across tasks, we use concatenation by default and evaluate the others as ablations (Section~S4).

\subsection{H: Exact-Balanced Intermediate Sharing}
\label{sec:oca-results}
\begin{figure}[t]
    \centering
    \includegraphics[width=0.83\columnwidth]{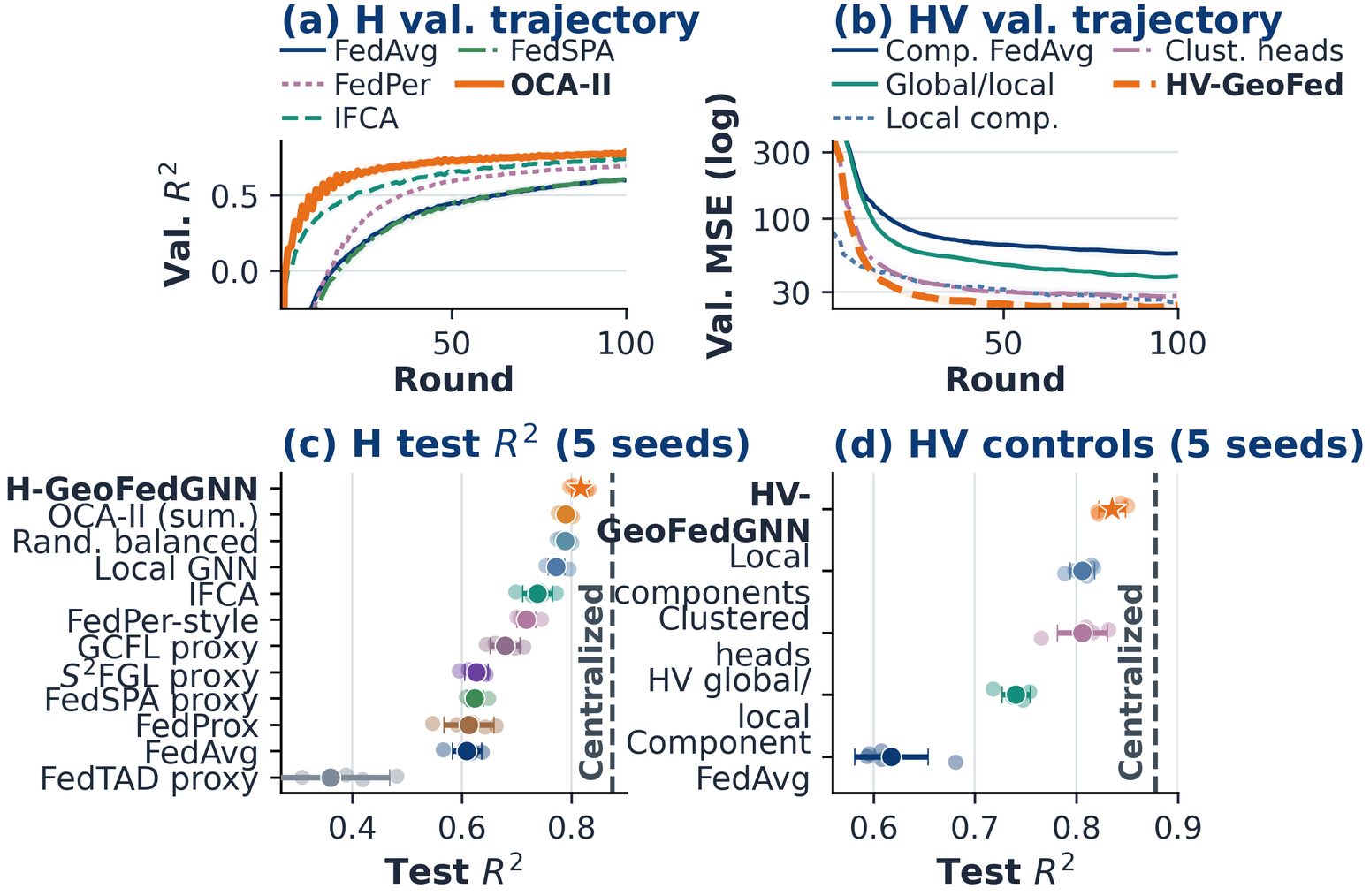}
    \caption{Five-seed London H and HV behaviour. Top: validation trajectories across communication rounds (summary-profile H in \textbf{(a)}; HV in \textbf{(b)}). Bottom: final test $R^2$ for H baselines \textbf{(c)} and HV component ablations \textbf{(d)}. Bands and markers denote mean $\pm$ s.d.}
    \label{fig:transfer-dynamics}
\end{figure}

\begin{figure}[t]
    \centering
    \includegraphics[width=0.83\columnwidth]{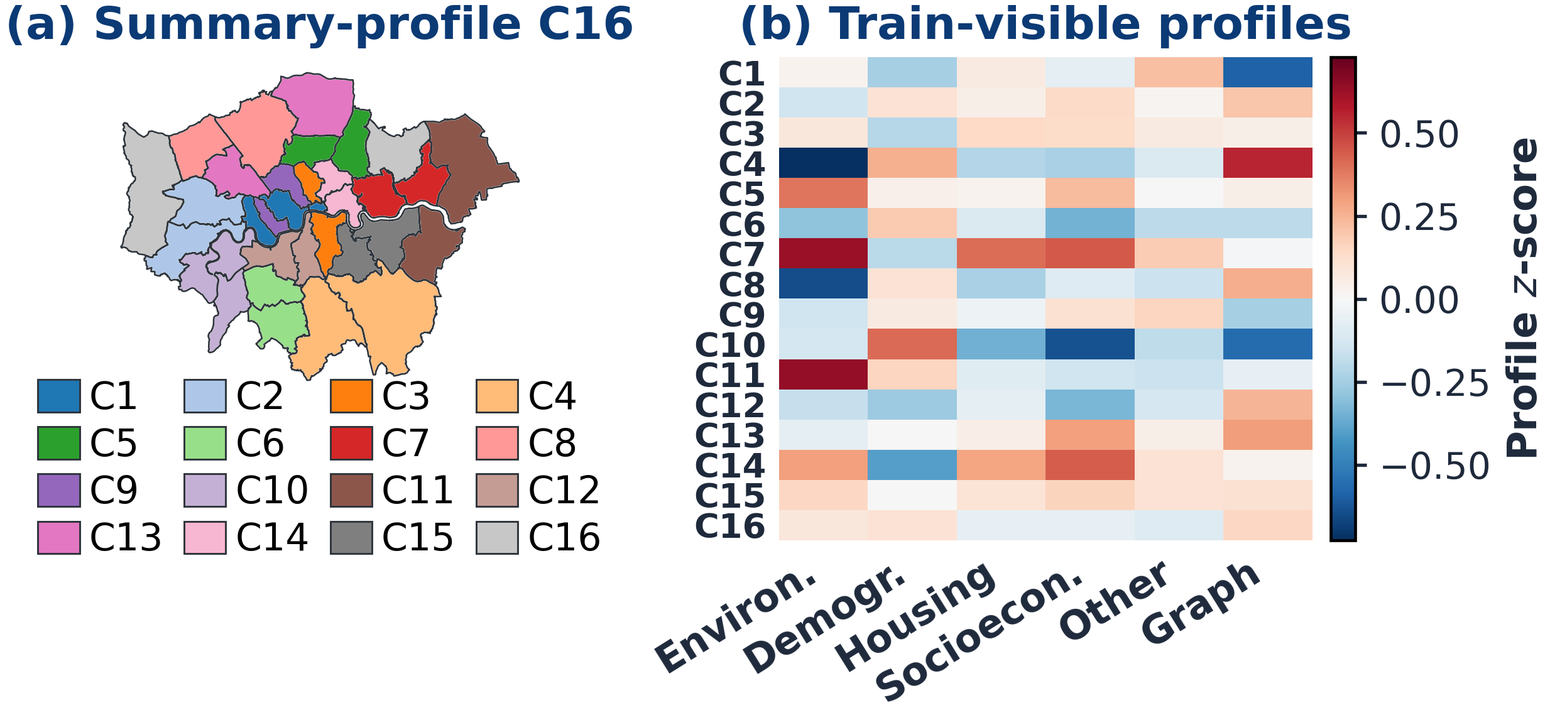}
    \caption{Validation-selected exact-balanced H sharing configuration at $C=16$: \textbf{(a)} summary-profile borough groups and \textbf{(b)} standardized borough summary features used for grouping.}
    \label{fig:oca-assignment}
\end{figure}

Under matched initialization and budgets across five runs, we disentangle group capacity, exact balance, and partner selection in OCA-II (Figure~\ref{fig:transfer-dynamics}c). Restricting global FedAvg ($0.609\pm0.027$) to $C{=}16$ unbalanced random groups ($0.790$) contributes $+0.181$ $R^2$ (95\% CI $[0.157,0.205]$), while exact-capacity balancing ($0.789\pm0.011$) preserves accuracy ($\Delta R^2=-0.001$) and eliminates 5--7 isolated singleton boroughs. With label-free summary profiles ($0.790\pm0.011$; Figure~\ref{fig:oca-assignment}), OCA-II realizes this balanced capacity without pre-training runs, outperforming IFCA ($0.738$) and FedPer-style ($0.717$) in every seed while matching random balanced grouping.

Whereas static summaries capture sharing scale rather than task affinity, co-training transfer profiles directly measure pairwise compatibility and lift OCA-II to $0.816\pm0.016$ (mean paired gain $+0.028$ over exact-balanced random groups, 95\% CI $[0.017,0.039]$), a gain that vanishes when pairwise scores are shuffled (Supplementary Section~S6). With transfer profiles, OCA-II exceeds local GNNs by $+0.044$ and borough random forests by $+0.051$ in every seed, lowering MAE in 26 of 33 boroughs. Removing within-borough edges collapses H $R^2$ by over $0.32$ to $0.456$ (Supplementary Section~S5), confirming reliance on local spatial message passing. Applying OCA-II grouping in original FedSPA, $S^2$FGL, and FedTAD code on binarized London classification likewise raises mean accuracy ($72.0{\to}76.0\%$, $83.5{\to}84.4\%$, and $85.8{\to}90.9\%$; Section~S8).

\subsection{HV: Component Transfer with COCA}
\label{sec:coca-results}

\begin{figure*}[t]
    \centering
    \includegraphics[width=0.72\textwidth]{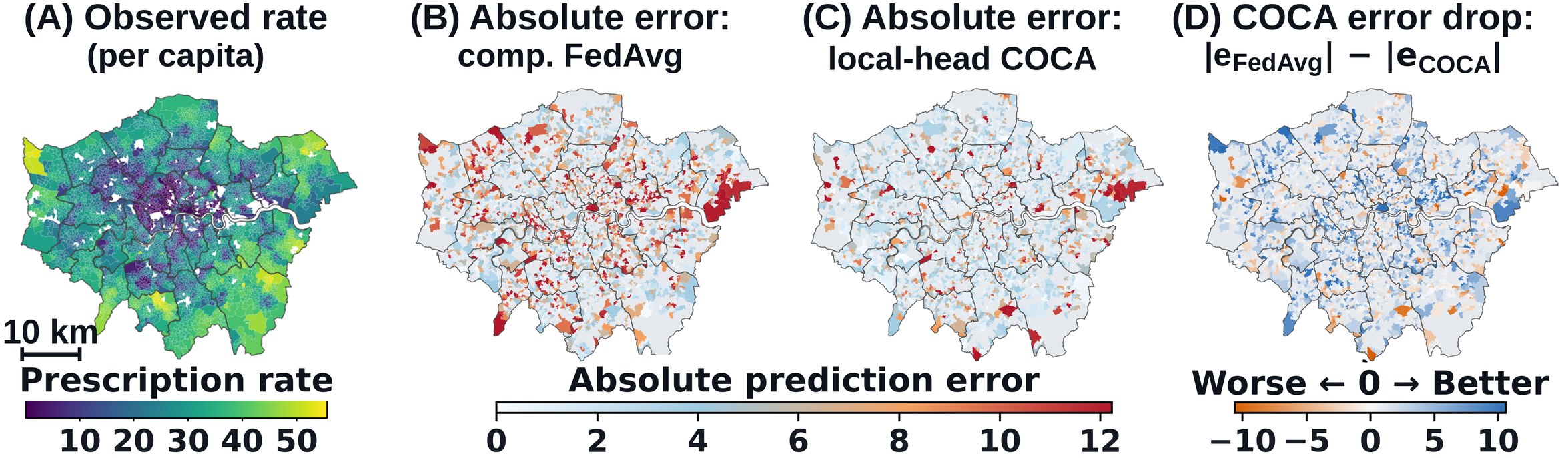}
    \caption{London outcome and HV spatial errors under component FedAvg and local-head COCA (blue: lower COCA error).}
    \label{fig:coca-spatial-errors}
\end{figure*}

\begin{table*}[t]
\centering
{\small
\setlength{\tabcolsep}{2.2pt}
\begin{tabularx}{\textwidth}{@{}p{0.115\textwidth} >{\raggedright\arraybackslash}p{0.255\textwidth} >{\raggedright\arraybackslash}p{0.255\textwidth} >{\raggedright\arraybackslash}X@{}}
\toprule
\textbf{Task} &
\textbf{V: feature-owner transfer} &
\textbf{H: jurisdiction-model transfer} &
\textbf{HV: component transfer} \\
\midrule

Shenzhen heat &
\textbf{Mean $\mathbf{.695{\pm}.019}$}; concat $.672{\pm}.016$; central $.773{\pm}.013$ &
\textbf{OCA-II $\mathbf{.648{\pm}.050}$}; local $.626{\pm}.009$; FedAvg $.534{\pm}.035$ &
\textbf{Grouped/local $\mathbf{.485{\pm}.037}$}; global/local $.476{\pm}.056$; FedAvg $.351{\pm}.019$ \\

India poverty &
\textbf{Mean $\mathbf{.641{\pm}.059}$}; concat $.605{\pm}.051$; central $.626{\pm}.070$ &
\textbf{$S^2$FGL $\mathbf{.616{\pm}.075}$}; FedAvg $.615{\pm}.081$; OCA-II $.604{\pm}.020$ &
\textbf{Global/local $\mathbf{.524{\pm}.114}$}; grouped/local $.446{\pm}.115$; FedAvg $-.194{\pm}.181$ \\

\bottomrule
\end{tabularx}}
\caption{External-task test $R^2$ over three seeds (bold: best federated method; HV uses local heads; full baselines in Section~S8).}
\label{tab:external-transfer}
\end{table*}

Hybrid performance improves when encoder and fusion-head transfer are separated. Component FedAvg reaches $R^2=0.617\pm0.036$; localizing fusion heads under global encoder sharing raises this to $0.740\pm0.014$, still below fully local components ($0.806\pm0.012$), whereas OCA-grouped encoders with local heads reach $0.835\pm0.013$. Head localization thus contributes $+0.123$ under global encoders, scoping encoder transfer to OCA groups adds $+0.095$, and grouped transfer exceeds fully local components by $+0.029$, holding across five independent data splits (Supplementary Section~S7). Retaining local heads also lowers inter-borough traffic from $20.819$ to $18.724$~MiB per round ($1.83$~GiB over 100 rounds versus $4.76$~GiB of intra-borough embedding traffic; Supplementary Section~S3.7), reducing errors across inner and outer London (Figure~\ref{fig:coca-spatial-errors}).

COCA also remains effective when boroughs lack entire agency datasets (Supplementary Section~S7). Across $10\text{--}40\%$ missing borough--agency pairs, COCA maintains $R^2$ of $0.817\text{--}0.829$, outperforming global typed encoders by $0.089\text{--}0.098$ and fully local training by $0.023\text{--}0.048$, as at least $90\%$ of active encoders retain a matching agency peer within their group. Under asymmetric coverage where only the six largest boroughs hold environmental data, COCA reaches $0.846$ versus $0.797$ for local training (95\% CI $[0.024,0.074]$) and lowers MAE across the 27 census-only boroughs by $17\%$ via shared census encoders.

\subsection{External Tasks and Transfer Scope}
\label{sec:external-results}
In London, borough borders sever a median $17\%$ of local edges ($6\text{--}23\%$ across 32 boroughs), yet border areas incur no higher error than interior areas; even an idealized test restoring two-hop cross-border neighbours during message passing leaves COCA border MAE at $3.69$ (Supplementary Section~S5), showing that regional heterogeneity outweighs severed border links. Supplementary Figure~S2 confirms across London, India, and Shenzhen that HV error reductions span both border and interior areas.

Externally (Table~\ref{tab:external-transfer}), V approaches or matches centralized performance across tasks. H outperforms local training on Shenzhen ($0.648$ with three-seed summary profiles, and $0.669$ with five-seed transfer profiles; Supplementary Section~S6), while trailing slightly on India, where 521 districts are split across eight regions. HV improves component FedAvg in both tasks, favouring grouped encoders in Shenzhen and global encoders in smaller-sample India (Section~S8).

\section{Related Work}

\textbf{Horizontal subgraph federation.} Horizontal FGL addresses missing cross-client links via topology recovery or approximation~\cite{zhang2021subgraph,lei2023fedcog,yang2024fedgtp}, and client drift via clustering, personalization, distillation, and spectral alignment~\cite{xie2021gcfl,tan2023fedstar,zhu2024fedtad,tan2025fedspa,tan2025s2fgl}. FED-PUB~\cite{baek2023personalized} and pFedGraph~\cite{ye2023pfedgraph} reweight aggregation via functional or cosine model similarity, whereas FedStar~\cite{tan2023fedstar} decouples structural and feature encoders. OCA-II instead fixes a validation-selected, exact-balanced partition of complete jurisdiction GNNs before training from summary or co-training transfer profiles.

\textbf{Vertical and hybrid graph federation.} Vertical FL and SplitNN exchange intermediate representations across aligned feature owners~\cite{vepakomma2018split,hardy2017private}, with graph extensions to node and link tasks~\cite{chen2020vertically,mai2023verfedgnn,liu2024svfgnn,ni2021fedvgcn,zhang2023glasu}. Combined H--V FL, SplitFed, layer-wise aggregation, and multi-view FL broaden partition interfaces~\cite{anees2026combined,thapa2022splitfed,lee2023fedlama,che2022fedmv}. Partial personalization separates shared and local parameters~\cite{pillutla2022federated}, MAS groups tasks by training affinity~\cite{zhuang2023mas}, FedMEMA shares modality encoders under missing modalities~\cite{dai2024fedmema}, and HiFi-Gas couples H and V federation hierarchically~\cite{sun2024hifigas}. COCA instead conditions transfer jointly on induced-subgraph visibility, typed encoder identity under local absence, and OCA-scoped sharing with local fusion.

\textbf{Federated urban spatial learning.} Urban GNNs support mobility, land-use, housing, and health applications~\cite{chai2018bike,jiang2022traffic,law2019take,liu2024explainable,zhao2026theory}, but generally assume centralized access to attributes and graph structure. Urban-data research documents cross-organizational governance constraints, fragmented metropolitan data ecosystems, and unequal data availability~\cite{janssen2020data,kitchin2021fragmented,cinnamon2013confronting}. GeoFedGNN turns these constraints into explicit V, H, and HV interfaces.

\section{Conclusion}

GeoFedGNN unifies federated spatial graph learning by mapping ownership to the transferable unit: agency embeddings in V, balanced jurisdiction-model groups in H, and typed components in HV. OCA-II separates sharing capacity from partner choice via exact-balanced grouping and co-training transfer profiles, while COCA transfers matching agency encoders and retains local fusion heads under full and partial agency availability. Across London, Shenzhen, and India, GeoFedGNN outperforms global averaging and local baselines, showing that ownership fixes the eligible transfer object while task structure governs fusion and sharing scope.

\section*{Acknowledgments}
We would like to thank the members of the HKUST(GZ) Urban Morphology Studio for their discussions. This work was supported by the Guangdong Basic and Applied Basic Research Foundation (202511515110224).

\bibliography{bibliography}

\clearpage
\appendix
\setcounter{secnumdepth}{2}
\setcounter{section}{0}
\setcounter{table}{0}
\setcounter{figure}{0}
\setcounter{algorithm}{0}
\setcounter{equation}{0}
\renewcommand{\thesection}{S\arabic{section}}
\renewcommand{\thetable}{S\arabic{table}}
\renewcommand{\thefigure}{S\arabic{figure}}
\renewcommand{\thealgorithm}{S\arabic{algorithm}}
\renewcommand{\theequation}{S\arabic{equation}}

\twocolumn[{%
  \centering
  {\LARGE\bf Supplementary Material\par}
  \vspace{0.5em}
  {\large GeoFedGNN: Unifying Urban Graph Federation through Ownership-Conditioned Transfer\par}
  \vspace{1.5em}
}]


\section{Evaluation Protocol and Visibility}
\label{sec:sup-protocol}

This appendix details the evaluation protocols, theoretical reductions, dataset specifications, and extended ablations supporting the main paper. Table~\ref{tab:sup-protocol-ledger} summarizes the experimental configurations; comparisons always match training budgets and schedules within each setting.

\begin{table}[htbp]
\centering
\caption{Evaluation protocols and diagnostic roles ($R$: communication rounds; $LE$: local epochs per round; $V$: local vertical update steps per round; $C/E$: centralized training epochs).}
\label{tab:sup-protocol-ledger}
\scriptsize
\begin{tabularx}{\columnwidth}{lXX}
\toprule
\textbf{Protocol} & \textbf{Configuration} & \textbf{Role}\\
\midrule
London-H & R100/LE5; five seeds & Primary H comparison and OCA-II analysis\\
London-HV & R100/V10; five seeds & Primary HV component-transfer ablations\\
London-V & R120; five seeds at $M{=}2$ and $M{=}10$, three at $M{=}5\text{--}20$ & Fusion and owner-count analysis\\
External & C80, V40, H20/LE2, HV10/LE2/V2; three seeds & External generalization on Shenzhen and India\\
Repeated-split HV & Five independent 70/15/15 splits; three training seeds per split & COCA split-level and borough-level robustness\\
Topology-access control & Controlled topology-access references & Decompose topology and aggregation effects\\
Ownership geometry & Fixed short communication budget & Effect of spatial-partition geometry\\
\bottomrule
\end{tabularx}
\end{table}

Main London C, H, HV, and primary V ($M{=}2$ and $M{=}10$) comparisons use five seeds, while multi-owner operator sweeps ($M\in\{5,10,20\}$), missing-owner sweeps, and external-task experiments use three seeds. Within each comparison, methods share the same split, random initialization, test mask, local-update budget, and communication schedule.

Unless otherwise stated, all experiments evaluate transductive prediction on a fixed observed graph using a 70/15/15 train/validation/test split over nodes with observed outcomes. Unlabelled areas remain in the spatial graph to preserve local contiguity during message passing, but are excluded from training losses and evaluation metrics. H and HV further restrict message passing to client-visible induced subgraphs.

Validation outcomes select the OCA-II profile option and cluster count $C$ by mean validation $R^2$ across the specified seeds, together with any explicitly tunable hyperparameters. Concatenation serves as the default V operator across datasets, while sum, mean, owner-gated weighting, and query-attention are evaluated as ablations. Test outcomes never determine ownership partitions, profile construction, group assignments, transfer weights, fusion choice, or model selection.

Test $R^2$ serves as the primary evaluation metric, with RMSE and MAE computed on the same test mask. Results report mean and standard deviation across the specified seeds.

\subsection{Stakeholders and information visibility}
\label{sec:sup-visibility}

Formally, the joint feature- and spatial-ownership partition $(\{F_m\}_{m=1}^{M},\{V_k\}_{k=1}^{K})$ over $G=(V,E)$ reduces to three special cases: setting $K{=}1,M{>}1$ yields pure vertical federation over aligned nodes $V$; setting $M{=}1,K{>}1$ yields pure horizontal subgraph federation over induced client graphs $\{G_k\}_{k=1}^K$; and setting $M{=}K{=}1$ recovers centralized spatial graph learning.

\begin{table}[htbp]
\centering
\caption{Representative governance roles.}
\label{tab:sup-stakeholders}
\scriptsize
\begin{tabularx}{\columnwidth}{lXX}
\toprule
\textbf{Actor} & \textbf{Locally controlled object} & \textbf{GeoFedGNN role}\\
\midrule
Environmental agency & Pollution, climate, and green-space attributes & Agency encoder in V/HV\\
Statistical office & Demographic and socioeconomic attributes & Agency encoder in V/HV\\
Health authority & Area-level service-use outcome & Target holder/local supervision\\
Local authority & Local nodes, edges, and boundary details & Jurisdiction client in H/HV\\
\bottomrule
\end{tabularx}
\end{table}

Tables~\ref{tab:sup-stakeholders} and~\ref{tab:sup-visibility} map representative urban stakeholders to the objects retained locally and exchanged across each interface. Because transmitted embeddings and parameter updates can still carry membership, feature-inversion, or structural signals, these visibility constraints define operational collaboration boundaries rather than formal cryptographic or differential-privacy guarantees (evaluated separately in Section~\ref{sec:sup-privacy-audit}).
\begin{table}[htbp]
\centering
\caption{Visibility and threat-model scope. Hidden objects are not transferred; this is not a formal privacy guarantee.}
\label{tab:sup-visibility}
\scriptsize
\begin{tabularx}{\columnwidth}{lXX}
\toprule
\textbf{Observer} & \textbf{Hidden raw object} & \textbf{Observed interface}\\
\midrule
V server & Feature blocks & Topology, embeddings, and embedding gradients\\
H server & Node tables, local edges, cross-client endpoints & Model updates and proxy-specific train statistics\\
HV server & Feature blocks, local subgraphs, cross-client endpoints & Typed component updates, presence masks, and released profiles\\
Neighbour client & Remote nodes and cross-boundary endpoints & No endpoint-level boundary data\\
\bottomrule
\end{tabularx}
\end{table}

\subsection{Method-family interface coverage}
\label{sec:sup-capability}

The visibility rules above distinguish direct support for an ownership
regime from a method that can be adapted only after changing its data or model
interface. Table~\ref{tab:capability} summarizes this distinction for
representative FL and FGL families. The entries describe interface coverage,
not empirical accuracy or formal privacy guarantees.

\begin{table*}[htbp]
\centering
\caption{Coverage of representative federated learning and federated graph learning families across the ownership regimes considered in this paper.
$\checkmark$: directly supported;
$\triangle$: adaptation or indirect support required;
$\times$: not supported.}
\label{tab:capability}
\scriptsize
\setlength{\tabcolsep}{3.0pt}
\begin{tabularx}{\textwidth}{@{}p{0.155\textwidth} X ccccc >{\raggedright\arraybackslash}p{0.165\textwidth}@{}}
\toprule
\textbf{Family}
& \textbf{Representative methods}
& \textbf{H}
& \textbf{V}
& \textbf{HV}
& \textbf{Spatial graph}
& \textbf{Urban/AI4S}
& \textbf{Transfer unit} \\
\midrule

Tabular FL
& FedAvg-MLP, SplitNN~\cite{mcmahan2017communication,vepakomma2018split}
& $\checkmark$
& $\checkmark$
& $\triangle$
& $\times$
& $\triangle$
& model or embedding \\

Global FL
& FedAvg, FedProx, SCAFFOLD, FedWon~\cite{mcmahan2017communication,li2020federated,karimireddy2020scaffold,zhuang2024fedwon}
& $\checkmark$
& $\times$
& $\triangle$
& $\triangle$
& $\triangle$
& complete model \\

Personalized/clustered FL
& FedPer, Ditto, IFCA, pFedGraph, MAS~\cite{arivazhagan2019fedper,li2021ditto,ghosh2020ifca,ye2023pfedgraph,zhuang2023mas}
& $\checkmark$
& $\times$
& $\triangle$
& $\triangle$
& $\triangle$
& model or head \\

Combined H/V and split FL
& H-OutFed, V-OutFed, SplitFed, HiFi-Gas~\cite{anees2026combined,thapa2022splitfed,sun2024hifigas}
& $\checkmark$
& $\checkmark$
& $\checkmark$
& $\times$
& $\triangle$
& hidden output or split model \\

Layer-wise and multi-view FL
& FedLAMA, FedMV, FedMEMA~\cite{lee2023fedlama,che2022fedmv,dai2024fedmema}
& $\checkmark$
& $\checkmark$
& $\triangle$
& $\triangle$
& $\triangle$
& layer or view representation \\

\midrule

FGL benchmarks
& FedGraphNN, OpenFGL, FedGraph~\cite{he2021fedgraphnn,li2024openfgl,wang2024fedgraph}
& $\checkmark$
& $\times$
& $\times$
& $\checkmark$
& $\triangle$
& complete model \\

Topology repair
& FedSage+, FedCog, FedGTP~\cite{zhang2021subgraph,lei2023fedcog,yang2024fedgtp}
& $\checkmark$
& $\times$
& $\times$
& $\checkmark$
& $\triangle$
& boundary information \\

Graph heterogeneity
& GCFL, FedStar, FedTAD, FedSPA, $S^2$FGL~\cite{xie2021gcfl,tan2023fedstar,zhu2024fedtad,tan2025fedspa,tan2025s2fgl}
& $\checkmark$
& $\times$
& $\times$
& $\checkmark$
& $\triangle$
& clusters or structure \\

Vertical GNNs
& VFGNN, VerFedGNN, SVFGNN, GLASU~\cite{chen2020vertically,mai2023verfedgnn,liu2024svfgnn,zhang2023glasu}
& $\times$
& $\checkmark$
& $\times$
& $\triangle$
& $\times$
& embeddings \\

\midrule

\textbf{\method{}}
& V-/H-/HV-\method{} with OCA-II and COCA
& $\checkmark$
& $\checkmark$
& $\checkmark$
& $\checkmark$
& $\checkmark$
& embeddings, models, and components \\

\bottomrule
\end{tabularx}
\end{table*}

\section{Ownership and Dataset Construction}
\label{sec:sup-data}

The main paper summarizes the three tasks and their ownership constructions. This section details the dataset specifications, observed-versus-controlled ownership partitions, preprocessing protocols, and client-support checks used for federated evaluation.

\subsection{Dataset and ownership specifications}
\label{sec:sup-dataset-manifest}
\begin{table*}[htbp]
\centering
\caption{Complete dataset and ownership specifications. London boroughs reflect real administrative boundaries; all feature-owner partitions and the Shenzhen and India spatial partitions are target-blind constructed partitions.}
\label{tab:sup-ownership-manifest}
\scriptsize
\setlength{\tabcolsep}{4.0pt}
\begin{tabularx}{\textwidth}{lXXX}
\toprule
\textbf{Task} & \textbf{Graph and target} & \textbf{Features and feature ownership} & \textbf{Spatial-unit ownership} \\
\midrule
London health & 4,994 LSOAs; per-capita anxiety-related prescription outcomes for 4,659 nodes; polygon-contiguity graph & 155 attributes (44 environmental, 48 demographic, 63 socioeconomic): $M{=}10$ semantic domains as primary V construction ($M\in\{2,5,10,20\}$ granularity sweep); $M{=}2$ environmental/census macro-agencies in HV (full and incomplete overlap) & 33 observed borough clients; each client receives its induced within-borough subgraph \\
Shenzhen heat & 9,709 street-scale polygons; 59,606 directed adjacency entries; land-surface temperature target; polygon-intersection graph & 18 attributes partitioned into three semantic blocks of sizes 4/8/6, covering built form, vegetation and water, and surface, terrain, and landscape characteristics & 10 target-blind coordinate-based clients; constructed spatial partition \\
India poverty & 521 districts; 4,888 directed adjacency entries; district-level poverty target; district-adjacency graph & Ten target-blind density, rate, and composition covariates partitioned into geography/scale, human-capital/labour, and composition/access blocks of sizes 3/3/4 & Eight target-blind coordinate macroregions containing 47--85 districts; constructed spatial partition \\
\bottomrule
\end{tabularx}
\end{table*}

The London feature-owner assignments are semantic domain partitions grounded in real data producers rather than restricted custody records. The primary V construction ($M{=}10$) organizes the 155 attributes into ten domains spanning pollution, climate, land cover, hydrology, demographics, housing, mobility, health, deprivation, and income, whereas $M{=}2$ groups them into environmental versus demographic/socioeconomic macro-agencies and $M\in\{5,10,20\}$ evaluate intermediate and finer multi-owner granularities. Exact column-to-owner mappings for every $M$ are provided in the released benchmark specification.

The baseline London HV evaluation composes the two macro-agency types ($M{=}2$) across all 33 boroughs under full overlap, while Section~\ref{sec:sup-missing-owners} evaluates $10\text{--}40\%$ missing borough--agency pairs and asymmetric six-borough environmental coverage. A shared owner index $m$ denotes semantic agency correspondence across boroughs without implying identical local feature distributions, encoder parameters, or fusion heads.

\subsection{Target eligibility and preprocessing}
\label{sec:sup-preprocessing}

Only the 4,659 London LSOAs with observed prescription outcomes enter the supervised train, validation, and test masks. The remaining 335 LSOAs retain attributes and topology as unsupervised transductive context but never contribute to losses or evaluation metrics. Missing London features are imputed without target information using neighbourhood and global feature statistics over the transductive graph, while scaling parameters are fitted only on training nodes and applied unchanged to validation, test, and unlabelled context areas. H and HV clients subsequently restrict message passing to their client-visible induced subgraphs.

All Shenzhen and India feature-owner and spatial-owner constructors are independent of target values and split labels. Their loaded feature matrices contain no missing values, although scaling is still refitted on each training mask. The India representation derives ten density, rate, and composition covariates from district census counts without using poverty outcomes.

\subsection{External client-support check}
\label{sec:sup-client-support}

Spatial constructions were retained only when every specified split provided sufficient local training and test support. The administrative India state partition fails this criterion because several small units contain empty training or test masks. Table~\ref{tab:sup-client-support} summarizes the support check motivating the eight-macroregion India construction.

\begin{table}[htbp]
\centering
\caption{External spatial-client support check.}
\label{tab:sup-client-support}
\scriptsize
\setlength{\tabcolsep}{1.8pt}
\begin{tabular*}{\columnwidth}{@{\extracolsep{\fill}}lrrrrl@{}}
\toprule
\textbf{Construction} & \textbf{$K$} & \textbf{Size range} & \textbf{Cross-edge} & \textbf{Empty tr./te.} & \textbf{Decision}\\
\midrule
Shenzhen coordinate & 10 & 339--1,485 & 2.16\% & 0/0 & retained\\
India state & 30 & 1--65 & 35.97\% & 1/5--6 & excluded\\
India coordinate & 8 & 47--85 & 8.27\% & 0/0 & retained\\
\bottomrule
\end{tabular*}
\end{table}

India macroregions are obtained via deterministic coordinate-only K-means clustering (20 initializations), yielding region sizes of 47, 50, 55, 63, 66, 75, 80, and 85 districts with at least 31 training and five test nodes per split. Unlike London's administrative boroughs, the Shenzhen coordinate clients and India macroregions serve as constructed experimental spatial partitions.

\section{Implementation, Algorithms, and Cost}
\label{sec:sup-method}

\subsection{Operational transfer protocol}
\label{sec:sup-contract}

Every jurisdiction contains a local encoder--fusion system. In V, aligned
agency embeddings are delivered to the target-side fusion server, and
embedding gradients are returned to feature owners. In H, one complete
jurisdiction GNN is the transfer unit. In HV, the server receives
agency-indexed encoder states and, when permitted by the selected head rule,
fusion-head states.

Let $a_{k,m}\in\{0,1\}$ record whether jurisdiction $k$ has owner type $m$.
When $a_{k,m}=0$, the corresponding fusion slot is fixed to zero, the encoder
receives no local gradient, and it is excluded from aggregation. COCA never
averages parameters carrying different owner identities. This implements a
shared semantic catalog with jurisdiction-specific availability; arbitrary
schema matching and many-to-many owner alignment are outside the evaluated
scope.

\subsection{Training hyperparameters and schedules}
\label{sec:sup-config}

Unless stated otherwise, graph encoders are two-layer GATv2 networks with two
attention heads, hidden dimension 64, embedding dimension 32, dropout 0.3, and
Adam optimization. The London H experiments use learning rate 0.01 and weight decay
$5\times10^{-4}$. Sample counts over locally supervised training nodes determine
aggregation weights.

\begin{table}[htbp]
\centering
\caption{Training schedules for neural experiments.}
\label{tab:sup-schedules}
\scriptsize
\setlength{\tabcolsep}{3pt}
\begin{tabularx}{\columnwidth}{@{}>{\raggedright\arraybackslash}p{0.26\columnwidth} >{\raggedright\arraybackslash}p{0.23\columnwidth} l >{\raggedright\arraybackslash}X@{}}
\toprule
\textbf{Experiment} & \textbf{Schedule} & \textbf{Seeds} & \textbf{Selection}\\
\midrule
London V ($M{=}2,10$) & R120 & 5 & default concat operator; matched split-learning VFL budget\\
London V ($M{=}5\text{--}20$) & R120 & 3 & multi-owner operator comparison\\
London H & R100/LE5 & 5 & profile and $C$ selected on validation $R^2$\\
London HV & R100/V10 & 5 & validation-selected $C{=}8$ OCA-II groups; head rule varied by ablation\\
External C / V / H / HV & E80; R40; R20/LE2; R10/LE2/V2 & 3 & fixed $C{=}4$ for grouped variants\\
\bottomrule
\end{tabularx}
\end{table}

Across London H comparisons, methods share the GATv2 backbone, fixed split, random initialization, local-epoch budget, and communication schedule; each baseline differs only in its local objective or server-side aggregation rule. Component FedAvg and all London HV variants use the same R100/V10 schedule and differ only in encoder- and fusion-head sharing scope. External schedules are reduced for computational cost but remain matched within each task and ownership regime.

For each H seed, all methods start from the same client initialization. FedAvg synchronizes those copies after the first local update; IFCA alone maintains its required candidate-model set. Under optional boundary-count sharing, a coordinating data custodian may release aggregate node, internal-edge, and cut-edge counts, but never cross-client endpoint identities. Each adapted baseline uses only the server-visible statistics permitted under this protocol.

\subsection{Architecture-matched centralized references}
\label{sec:sup-centralized-references}

London federated results are compared against regime-specific centralized models matching the corresponding GeoFedGNN architecture (multi-branch GATv2 for V and HV; pooled H-matched GATv2 for H). Single-branch Centralized GATv2 ($0.870\pm0.009$) serves as a common pooled spatial reference.

\begin{table}[htbp]
\centering
\caption{Architecture-matched London centralized references.}
\label{tab:sup-matched-references}
\scriptsize
\setlength{\tabcolsep}{4pt}
\begin{tabular}{@{}lcc@{}}
\toprule
\textbf{Regime} & \textbf{GeoFedGNN $R^2$} & \textbf{Centralized $R^2$} \\
\midrule
V ($M{=}10$) & $0.818\pm0.021$ & $0.884\pm0.006$ \\
H ($C{=}16$, transfer) & $0.816\pm0.016$ & $0.875\pm0.015$ \\
H ($C{=}16$, summary) & $0.790\pm0.011$ & $0.875\pm0.015$ \\
HV ($M{=}2$) & $0.835\pm0.013$ & $0.878\pm0.012$ \\
\bottomrule
\end{tabular}
\end{table}

The V reference uses an $M{=}10$ multi-branch concat model; the H reference uses the pooled H-matched GATv2 architecture; and the HV reference uses the $M{=}2$ multi-branch concat architecture (with HV retaining $95.1\%$ of centralized $R^2$ on identical splits).

\subsection{London baseline definitions}
\label{sec:sup-london-baselines}

Table~3 of the main paper reports baseline categories and predictive performance. Tables~\ref{tab:sup-london-baselines-v} and~\ref{tab:sup-london-baselines-hv} summarize the mechanism and experimental role of each comparison. Adapted baselines adjust classification-oriented or global FL methods to spatial node regression under induced-subgraph visibility; Supplementary Section~S8 specifies their retained and omitted components.

\begin{table*}[htbp]
\centering
\caption{Definitions of the centralized, tabular, and vertical London comparisons.}
\label{tab:sup-london-baselines-v}
\footnotesize
\setlength{\tabcolsep}{4pt}
\begin{tabularx}{\textwidth}{@{}l p{0.24\textwidth} X X@{}}
\toprule
\textbf{Regime} & \textbf{Method} & \textbf{Mechanism} & \textbf{Experimental role} \\
\midrule
C & Centralized GATv2 & Pooled single-branch spatial model & Common pooled spatial reference \\
C & Centralized XGBoost & Non-spatial boosted trees & Strong centralized tabular reference \\
C & Centralized MLP & Non-spatial neural network & Feed-forward reference \\
\midrule
H-tabular & Local random forest & Borough-local tabular trees & Strong non-graph local reference \\
H-tabular & Local MLP & Borough-local tabular neural model & No graph and no model sharing \\
H-tabular & FedAvg-MLP & Global averaging of the tabular neural model & Generic tabular federation \\
H-tabular & FedProx-MLP & Proximal regularization of the global tabular model & Tabular client-drift control \\
H-tabular & FedPer-MLP & Shared tabular encoder with borough-local heads & Tabular personalization control \\
\midrule
V & Centralized multi-branch GATv2 ($M{=}10$) & Pooled model matching the $M{=}10$ concat architecture & Architecture-matched V reference \\
V & Split-learning VFL & End-to-end exchange of owner embeddings and cut-layer gradients & Direct vertical-learning baseline \\
V & V-GeoFedGNN concat & Ordered concatenation of agency embeddings & Default V configuration \\
V & V-GeoFedGNN sum & Element-wise addition of agency embeddings & Dimension-stable fusion control \\
V & V-GeoFedGNN mean & Normalized element-wise embedding average & Parameter-free normalized control \\
V & V-GeoFedGNN owner-gated & Learned owner-conditioned embedding weights & Dimension-stable learned fusion \\
V & V-GeoFedGNN query-attention & Owner-query attention with residual owner embeddings & Higher-capacity interaction ablation \\
\bottomrule
\end{tabularx}
\end{table*}

\begin{table*}[htbp]
\centering
\caption{Definitions of the horizontal and hybrid London comparisons.}
\label{tab:sup-london-baselines-hv}
\footnotesize
\setlength{\tabcolsep}{4pt}
\begin{tabularx}{\textwidth}{@{}l p{0.25\textwidth} X X@{}}
\toprule
\textbf{Regime} & \textbf{Method} & \textbf{Mechanism} & \textbf{Experimental role} \\
\midrule
H & Centralized H-matched GATv2 & Pooled model matching the complete H-client architecture & Architecture-matched H reference \\
H & FedAvg / one cluster & Global averaging over induced borough subgraphs & Global-sharing baseline \\
H & FedProx & Proximal regularization toward the global model & Client-drift control \\
H & Local GNN / 33 clusters & Independent model for every borough & No-transfer baseline \\
H & FedPer-style & Shared graph encoder with borough-local prediction heads & Local-head personalization control \\
H & GCFL-style update clustering & Client grouping from model-update vectors & Dynamic update-clustering adaptation \\
H & IFCA train-risk & Candidate-model assignment based on local training risk & Dynamic-assignment adaptation \\
H & FedSPA prior-HBDA & Feature-frequency bias aggregation & Regression-adapted FedSPA baseline \\
H & $S^2$FGL-FGMA & Local/global low--high frequency alignment & Regression-adapted spectral baseline \\
H & FedTAD-DFKD & Local-to-global pseudo-graph distillation & Regression-adapted distillation baseline \\
H & Exact-balanced random, $C{=}16$ & Target-blind equal-sized random borough groups & Capacity-matched random-grouping ablation \\
H & H-GeoFedGNN (OCA-II, summary) & Exact-balanced sharing from train-visible summary profiles & Label-free deterministic membership rule \\
H & H-GeoFedGNN (OCA-II) & Exact-balanced sharing from pre-measured co-training transfer profiles & Primary partner-matched H configuration \\
\midrule
HV & Centralized multi-branch GATv2 ($M{=}2$) & Pooled model matching the two-owner hybrid architecture & Architecture-matched HV reference \\
HV & Component FedAvg & Global averaging of all agency encoders and fusion heads & Whole-component averaging baseline \\
HV & Fully local components & Local retention of all encoders and fusion heads & No component transfer \\
HV & Global encoders/local heads & Global typed-encoder sharing with jurisdiction-local heads & Local-head personalization control \\
HV & COCA, grouped/clustered heads & OCA-grouped encoders and fusion heads & Component-aware clustered transfer \\
HV & COCA, grouped/local heads & OCA-grouped typed encoders with jurisdiction-local heads & Primary typed encoder-transfer configuration \\
\bottomrule
\end{tabularx}
\end{table*}

\subsection{OCA-II profile construction and assignment}
\label{sec:sup-oca-algorithm}

OCA-II supports two modular pre-training client profiles: (i) label-free summary profiles concatenating training-visible attribute means, local graph statistics (node counts and internal-edge density), and an optional pre-shared aggregate cut-edge count per jurisdiction (with no remote node identifier or endpoint exposed; deployments that omit boundary aggregates use attribute-only summaries); and (ii) co-training transfer profiles $\mathbf G=[G_{ij}]\in\mathbb R^{K\times K}$ built from one-off pre-training pairwise validation gains $G_{ij}=S_i+S_j-P_{ij}$, where $P_{ij}$ is the summed validation loss under two-client co-training (detailed in Subsection~\ref{sec:sup-oca-transfer-profile}).

\begin{algorithm}[htbp]
\caption{OCA-II validation-selected jurisdiction sharing}
\label{alg:sup-oca}
\begin{algorithmic}[1]
\STATE \textbf{Input:} induced subgraphs $\{G_k\}$, client profiles $\{\mathbf p_k\}$ (or pairwise gains $\mathbf G$), profile options $\mathcal P$, candidate counts $\mathcal C$, seeds $\mathcal S$
\FOR{each $(P,C)\in\mathcal P\times\mathcal C$ and $s\in\mathcal S$}
  \STATE Standardize Euclidean profiles and fit $C$ K-means centroids (or score equal-sized groups directly under $\mathbf G$)
  \STATE Solve equal-capacity linear assignment for group memberships
  \STATE Freeze the jurisdiction-to-group assignment
  \FOR{round $r=1,\ldots,R$}
    \STATE Optimize each jurisdiction GNN on its induced subgraph
    \STATE Sample-weight and average complete GNN states within each group
  \ENDFOR
  \STATE Record validation metrics while holding out test nodes
\ENDFOR
\STATE Select $(P,C)$ by mean validation $R^2$ and report its final test metrics
\end{algorithmic}
\end{algorithm}

For Euclidean profiles, candidate coordinates are standardized across clients, K-means with ten initializations provides centroids, and replicating each centroid $q_c\in\{\lfloor K/C\rfloor,\lceil K/C\rceil\}$ times casts equal-capacity grouping as a standard linear-sum assignment. Splits, capacities, and selected assignments are fixed prior to the federated training run.

Validation selects $C=16$ for London H ($C=8$ for London HV), after which group membership and the round-wise aggregation rule remain frozen throughout training.

\subsection{COCA component update}
\label{sec:sup-coca-algorithm}

For group $\mathcal K_c$ and owner $m$, define
$\mathcal K_{c,m}=\{k\in\mathcal K_c:a_{k,m}=1\}$. After local vertical
optimization, the encoder update is
\begin{equation}
\theta_{c,m}^{(r+1)}
=
\sum_{k\in\mathcal K_{c,m}}
\frac{n_k}{\sum_{j\in\mathcal K_{c,m}}n_j}
\widetilde{\theta}_{k,m}^{(r+1)},
\qquad (\mathcal K_{c,m}\neq\varnothing).
\label{eq:sup-coca}
\end{equation}
Only jurisdictions in $\mathcal K_{c,m}$ receive this aggregate (when $\mathcal K_{c,m}=\varnothing$, update $(c,m)$ is skipped). Clustered-head
COCA applies the same group scope to fusion heads; local-head COCA leaves every
head at its locally optimized value.

\begin{algorithm}[htbp]
\caption{COCA typed component transfer}
\label{alg:sup-coca}
\begin{algorithmic}[1]
\STATE \textbf{Input:} groups $\{\mathcal K_c\}$, encoders $\theta_{k,m}$, heads $\phi_k$, availability $a_{k,m}$, head rule $h$
\FOR{outer round $r=1,\ldots,R$}
  \STATE Each jurisdiction updates its available encoders and local head on $G_k$
  \FOR{group $c$ and owner type $m$}
    \IF{$\mathcal K_{c,m}\neq\varnothing$}
      \STATE Aggregate $\{\theta_{k,m}:k\in\mathcal K_{c,m}\}$ and return to $\mathcal K_{c,m}$
    \ENDIF
  \ENDFOR
  \IF{$h=\textsc{clustered}$}
    \STATE Aggregate fusion heads within each $\mathcal K_c$
  \ELSE
    \STATE Keep all $\phi_k$ local
  \ENDIF
\ENDFOR
\end{algorithmic}
\end{algorithm}

\subsection{Communication, storage, and assignment cost}
\label{sec:sup-cost}

Let $P_H$ be the complete H-model size, $P_m$ the size of owner encoder $m$,
and $P_\phi$ the head size. FedAvg and OCA-II each transfer $K P_H$ parameters
in both directions per round; OCA-II changes server aggregation and stores
$C P_H$ parameters. Local-head COCA transfers
$K\sum_m P_m$ instead of $K(\sum_mP_m+P_\phi)$.

\begin{table}[htbp]
\centering
\caption{London transfer and server-storage cost (FP32).}
\label{tab:sup-complexity}
\scriptsize
\setlength{\tabcolsep}{2pt}
\begin{tabular*}{\columnwidth}{@{\extracolsep{\fill}}lrrr@{}}
\toprule
\textbf{Method} & \textbf{Upload/round} & \textbf{Download/round} & \textbf{Server params}\\
\midrule
H FedAvg & 1,883,937 & 1,883,937 & 57,089\\
H-GeoFedGNN ($C=16$) & 1,883,937 & 1,883,937 & 913,424\\
HV component FedAvg & 2,728,737 & 2,728,737 & 82,689\\
HV-GeoFedGNN, local heads & 2,454,144 & 2,454,144 & 594,944\\
\bottomrule
\end{tabular*}
\end{table}

OCA-II adds K-means and one $K\times K$ linear-sum assignment before training,
but no extra per-round client traffic; when using the co-training transfer profile, one-off two- and three-client co-training evaluation executes once independently in parallel prior to federation ($\approx 70$ full H-run equivalents in local updates). In the London HV model ($M{=}2$, R100/V10), retaining local heads lowers round-wise inter-borough parameter transfer from $20.819$ to $18.724$~MiB ($10.1\%$, totaling $1.83$~GiB across 100 rounds), alongside $4.76$~GiB of cumulative intra-borough node-embedding and gradient exchanges across the $100\times 10$ local V steps (under $M{=}5$ with $0\%/20\%/40\%$ missing borough--agency pairs, intra-borough payload scales to $11.91/9.53/7.14$~GiB and inter-borough encoder payload to $3.11/2.48/1.89$~GiB). In pure V federation ($N{=}4{,}994$, $d{=}64$, R120), each active owner exchanges $1.22$~MiB per step (versus $0.22$~MiB per complete H model), so total payload and wall-clock runtime scale linearly from $0.57$~GiB and $3.9$~s at $M{=}2$ to $5.72$~GiB and $21.1$~s at $M{=}20$.

\section{Vertical Fusion Operators}
\label{sec:sup-v}

Complementing the multi-owner scaling results in Table~4 of the main paper, Table~\ref{tab:sup-v-operators} summarizes the representation dimension and structural properties of each V-GeoFedGNN fusion operator.

\begin{table}[htbp]
\centering
\caption{V-GeoFedGNN fusion operators for owner embeddings of width $d$.}
\label{tab:sup-v-operators}
\scriptsize
\begin{tabularx}{\columnwidth}{lXX}
\toprule
\textbf{Operator} & \textbf{Fusion representation} & \textbf{Property}\\
\midrule
Concat & Ordered concatenation; width $Md$ & Preserves every owner coordinate\\
Sum & Element-wise sum; width $d$ & Dimension stable across $M$\\
Mean & Normalized element-wise sum; width $d$ & Controls embedding magnitude as $M$ grows\\
Owner-gated & Softmax-weighted owner embeddings; width $d$ & Learns owner-conditioned contributions\\
Query-attention & Owner-query attention concatenated with original embeddings & Adds cross-owner interaction and residual coordinates\\
\bottomrule
\end{tabularx}
\end{table}

Owner-gated weights depend on both the current embedding and an owner-identity
encoding. Query-attention uses the first active feature owner as query,
attends over all available owner embeddings, and concatenates the attended
representation with the original owner sequence. It is therefore an
interaction/capacity ablation rather than a parameter-matched replacement.

Main $M{=}2$ and matched $M{=}10$ comparisons use five seeds, while the $M{=}5\text{--}20$ operator sweep uses three seeds. Under strictly matched $M{=}10$ feature owners, initialization, and 120 update rounds across five seeds, V-GeoFedGNN concat reaches $0.818\pm0.021$ versus $0.814\pm0.027$ for end-to-end split-learning VFL (ahead in 4/5 seeds; $0.814$ vs.\ $0.809$ across a ten-seed evaluation, ahead in 9/10).
Concatenation serves as the default V operator across datasets, with the remaining operators evaluated as ablations. The changing operator ordering across London, Shenzhen, and India indicates that no single fusion operator dominates universally and motivates validation-based selection when deploying new tasks.

\section{Horizontal Topology and Partition Geometry}
\label{sec:sup-h-stress}

\subsection{Controlled topology decomposition}

Table~\ref{tab:sup-h-decomposition} evaluates a controlled topology-access protocol under a shorter uniform training budget (separate from the main 100-round evaluation), comparing strict within-borough subgraphs against an idealized full-graph message-passing upper bound in which clients pass messages across unsevered city-wide edges while still supervising only on local borough labels.

\begin{table}[htbp]
\centering
\caption{Controlled topology-access decomposition on London.}
\label{tab:sup-h-decomposition}
\scriptsize
\setlength{\tabcolsep}{3pt}
\begin{tabular*}{\columnwidth}{@{\extracolsep{\fill}}lcc@{}}
\toprule
\textbf{Mode} & \textbf{$R^2$ mean $\pm$ std} & \textbf{Gap to pooled GATv2}\\
\midrule
Centralized GATv2 & 0.734 & --\\
Centralized XGBoost & 0.660 & $-0.074$\\
Centralized MLP & 0.603 & $-0.131$\\
Local (full-graph edges) & $0.652\pm0.008$ & $-0.082$\\
Local induced subgraph & $0.660\pm0.016$ & $-0.074$\\
FedAvg (full-graph edges) & $0.655\pm0.010$ & $-0.079$\\
FedAvg induced subgraph & $0.655\pm0.016$ & $-0.079$\\
FedProx induced subgraph & $0.644\pm0.008$ & $-0.090$\\
Boundary diagnostic & $0.651\pm0.008$ & $-0.083$\\
\bottomrule
\end{tabular*}
\end{table}

The close full-graph and induced-subgraph results show that removed
cross-borough edges alone do not explain the H gap in this controlled setting.
Client heterogeneity and the transfer rule remain material.

\subsection{Spatial-partition geometry under a short budget}

\begin{table}[htbp]
\centering
\caption{Effect of spatial-partition geometry across 33 clients under a short communication budget.}
\label{tab:sup-spatial-ownership}
\scriptsize
\setlength{\tabcolsep}{2.5pt}
\begin{tabular*}{\columnwidth}{@{\extracolsep{\fill}}lccc@{}}
\toprule
\textbf{Ownership} & \textbf{$R^2$} & \textbf{Cross-edge ratio} & \textbf{Size std.}\\
\midrule
London boroughs & $0.209\pm0.054$ & 0.086 & 41.3\\
Coordinate clusters & $0.227\pm0.047$ & 0.083 & 42.7\\
Random ownership & $0.328\pm0.101$ & 0.970 & 12.5\\
\bottomrule
\end{tabular*}
\end{table}

Random ownership balances client sizes but destroys spatial locality, producing
a 0.970 cross-client edge ratio. Its higher short-budget $R^2$ is therefore
not a more realistic spatial-owner design. The experiment shows that ownership
geometry changes both client balance and locally visible topology.

\subsection{Within-borough edge removal and cross-border neighbour restoration}
\label{sec:sup-boundary-halo}

To verify graph-specific value within actual H training (R100/LE5, $C{=}16$), removing all non-self within-borough edges while holding client features, group assignments, initialization, and update budgets fixed collapses London test $R^2$ by over $0.32$ to $0.456$ across three paired seeds ($0.793{\to}0.413$, $0.778{\to}0.466$, and $0.779{\to}0.489$).

Across London's 33 boroughs, administrative boundaries sever $8.56\%$ of city-wide edges and a median $17\%$ of each borough's non-self edges ($6\text{--}23\%$ across 32 boroughs; $71\%$ in City of London), placing $1{,}197$ of $4{,}994$ LSOAs ($24.0\%$) directly on a cross-borough edge. Table~\ref{tab:sup-halo-diagnostic} compares strict within-borough message passing against an idealized upper-bound test that restores two-hop cross-border neighbour topology and agency features during message passing while keeping local supervision, grouping, and aggregation unchanged.

\begin{table}[htbp]
\centering
\caption{London strict within-borough subgraphs versus idealized two-hop cross-border neighbour restoration for summary-profile H and grouped/local HV across three paired seeds.}
\label{tab:sup-halo-diagnostic}
\scriptsize
\setlength{\tabcolsep}{3pt}
\begin{tabularx}{\columnwidth}{@{}lXccc@{}}
\toprule
\textbf{System} & \textbf{Region / Metric} & \textbf{Strict} & \textbf{2-hop restored} & \textbf{Restored $-$ Strict}\\
\midrule
H ($C{=}16$) & Overall test $R^2$ & $0.783\pm0.008$ & $0.767\pm0.015$ & $-0.016$\\
H ($C{=}16$) & Border MAE & $4.093$ & $4.684$ & $+0.592$\\
H ($C{=}16$) & 1-hop / Interior MAE & $4.018$ / $4.679$ & $4.110$ / $4.729$ & $+0.092$ / $+0.050$\\
\midrule
HV ($C{=}8$) & Overall test $R^2$ & $0.827\pm0.009$ & $0.839\pm0.007$ & $+0.012$\\
HV ($C{=}8$) & Border MAE & $3.694$ & $3.689$ & $-0.005$\\
HV ($C{=}8$) & 1-hop / Interior MAE & $3.186$ / $3.755$ & $3.243$ / $3.369$ & $+0.057$ / $-0.386$\\
\bottomrule
\end{tabularx}
\end{table}

Under strict induced visibility, border areas do not exhibit higher error than interior areas in either H ($4.093$ vs.\ $4.679$) or HV ($3.694$ vs.\ $3.755$). Restoring two-hop cross-border neighbours does not improve H and leaves mean HV border MAE virtually unchanged ($3.689$ vs.\ $3.694$), with no positive correlation between a borough's cut-edge ratio and error reduction ($|\rho|\le 0.16$ across seeds).

\section{OCA-II Capacity and Assignment Analysis}
\label{sec:sup-oca-audit}

OCA-II decouples exact-balanced group capacity ($C$) from the client profile $\mathbf p_k$ used for partner assignment. Table~\ref{tab:sup-oca-strengthening} evaluates the label-free summary profile across candidate group counts $C\in\{2,4,8,16\}$ against capacity-matched random balanced assignments on the three-seed capacity-selection sweep, while Subsection~\ref{sec:sup-oca-transfer-profile} disentangles group capacity, exact balance, and co-training transfer-profile partner selection at fixed $C{=}16$ on the five-seed H evaluation.

\begin{table}[htbp]
\centering
\caption{Capacity-matched summary-profile OCA-II versus random balanced assignment across $C$ on the three-seed capacity-selection sweep (R100/LE5; five-seed fixed-$C{=}16$ evaluation in Table~\ref{tab:sup-oca-decomposition}).}
\label{tab:sup-oca-strengthening}
\scriptsize
\setlength{\tabcolsep}{3pt}
\begin{tabular*}{\columnwidth}{@{\extracolsep{\fill}}cccc@{}}
\toprule
\textbf{$C$} & \textbf{Summary OCA-II} & \textbf{Random balanced} & \textbf{Difference}\\
\midrule
2 & $0.690$ & $0.697$ & $-0.007$\\
4 & $0.724$ & $0.765$ & $-0.042$\\
8 & $0.775$ & $0.794$ & $-0.019$\\
16 & $0.783\pm0.005$ & $0.787\pm0.010$ & $-0.004\pm0.014$\\
\bottomrule
\end{tabular*}
\end{table}

Validation selects $C=16$ for London H. Under the label-free summary profile, random exact-balanced sharing at the same capacity performs comparably, supporting two conclusions: intermediate exact-balanced capacity is the dominant driver of the H gain over global aggregation, and train-visible summary statistics provide a reproducible, label-free deterministic realization of that capacity without adding partner-selection accuracy on their own.

The assignment map in the main paper visualizes the $C=16$ summary-profile groups and standardized train-visible dimensions: jurisdictions in the same group need not be geographically adjacent because profiles summarize attributes and graph structure rather than spatial coordinates.

\subsection{Factorized grouping analysis and co-training transfer profiles}
\label{sec:sup-oca-transfer-profile}

Static attribute and graph summaries realize balanced sharing capacity without labels or pre-training runs, whereas co-training transfer profiles directly measure pairwise task compatibility to guide partner selection. Table~\ref{tab:sup-oca-decomposition} disentangles group capacity, exact balance, and partner selection across five matched seeds with identical model initializations and training budgets (R100/LE5). The pairwise validation-gain matrix $\mathbf G=[G_{ij}]\in\mathbb R^{K\times K}$ is measured once before federated training via $G_{ij}=S_i+S_j-P_{ij}$ from isolated ($S_i,S_j$) and summed two-client ($P_{ij}$) validation losses; positive-semidefinite spectral coordinates of $\mathbf G$ feed the K-means balanced-assignment solver of Eq.~(2), while direct transfer matching maximizes within-group gain $\mathbf G$ over equal-capacity pairs (and validation-scored triples whenever $K\bmod C\neq 0$, such as the single three-borough group at $K{=}33,C{=}16$).

\begin{table}[htbp]
\centering
\caption{Factorized London H grouping analysis across five seeds ($C{=}16$, R100/LE5).}
\label{tab:sup-oca-decomposition}
\scriptsize
\setlength{\tabcolsep}{2.5pt}
\begin{tabularx}{\columnwidth}{@{}Xccc@{}}
\toprule
\textbf{Variant} & \textbf{Test $R^2$} & \textbf{Paired $\Delta R^2$} & \textbf{Paired 95\% CI}\\
\midrule
FedAvg ($C{=}1$) & $0.609\pm0.027$ & -- & --\\
$+$ Capacity: unbalanced random $C{=}16$ & $0.790$ & $+0.181$ (5/5) & $[+0.157,+0.205]$\\
$+$ Balance: exact-balanced random $C{=}16$ & $0.789\pm0.011$ & $-0.001$ (2/5) & $[-0.016,+0.012]$\\
$+$ Summary profile (OCA-II) & $0.790\pm0.011$ & $+0.001$ (4/5) & $[-0.008,+0.011]$\\
$+$ Transfer profile (spectral K-means) & $0.808$ & $+0.020$ (5/5) & $[+0.009,+0.029]$\\
$+$ Transfer profile (direct matching) & $\mathbf{0.816\pm0.016}$ & $\mathbf{+0.028}$ (5/5) & $[+0.017,+0.039]$\\
\bottomrule
\end{tabularx}
\end{table}

Direct transfer-matched OCA-II exceeds 366 of 375 exact-balanced random partitions across the five seeds, outperforms validation-selected best-of-70 random balanced partitions ($0.805$, $\Delta R^2=+0.012$, CI $[+0.007,+0.018]$, 5/5 seeds), and loses its advantage when gain matrices are shuffled across borough identities ($0.788\text{--}0.797$). Pre-training two- and three-client co-training evaluation requires approximately 70 full H-run equivalents in local-update steps and executes once independently in parallel before federation. Under a dedicated five-seed H20/LE2 transfer-matching evaluation ($C{=}4$, distinct from the three-seed summary-profile baseline in Table~5 of the main paper), direct transfer matching improves over random exact-balanced grouping on Shenzhen ($0.669\pm0.033$ vs.\ $0.613$, $+0.057$, 5/5 seeds) but not on eight-macroregion India ($0.545\pm0.069$ vs.\ $0.573$, 1/5 seeds).

\section{COCA Paired Effects and Diagnostics}
\label{sec:sup-coca-audit}

Building on the HV factorial results in Table~3 of the main paper, this section examines paired component contrasts, incomplete agency availability, repeated-split robustness, and within-group parameter dispersion.

\subsection{Paired component effects}

\begin{table}[htbp]
\centering
\caption{COCA effects over five matched seeds. Positive MAE values indicate lower error for the first condition.}
\label{tab:sup-coca-paired-effects}
\scriptsize
\setlength{\tabcolsep}{2.5pt}
\begin{tabular*}{\columnwidth}{@{\extracolsep{\fill}}lcc@{}}
\toprule
\textbf{Contrast} & \textbf{$\Delta R^2$} & \textbf{MAE reduction}\\
\midrule
Local vs. global head (global encoders) & $+0.123$ & $+1.183$\\
OCA vs. global encoder scope (local heads) & $+0.095$ & $+1.239$\\
Transferred vs. fully local encoder & $+0.029$ & $+0.358$\\
Local vs. clustered OCA head & $+0.029$ & $+0.450$\\
\bottomrule
\end{tabular*}
\end{table}

Head localization is the largest single factor under full agency overlap, yet global encoders with local heads ($0.740$) still fall below fully local components ($0.806$); only OCA-scoped typed encoder sharing lifts HV above fully local training ($0.835$, ahead in all five seeds). Thus COCA is not reducible to FedPer-style personalization: head locality preserves jurisdiction-specific cross-agency fusion, whereas typed component eligibility governs which encoders transfer and at what scope.

\subsection{Incomplete and asymmetric agency coverage}
\label{sec:sup-missing-owners}

Table~\ref{tab:sup-missing-sweep} evaluates availability-masked COCA ($a_{k,m}\in\{0,1\}$, $M{=}2$, $C{=}8$, R100/V10, three matched seeds) as $10\%$ to $40\%$ of borough--agency pairs are removed at random, alongside an asymmetric coverage regime in which environmental data are present only in the six largest London boroughs while all 33 boroughs hold census features.

\begin{table}[htbp]
\centering
\caption{London HV under incomplete and asymmetric agency coverage (test $R^2$). Peer cov.\ denotes active environmental/census encoders retaining at least one matching agency peer in their group.}
\label{tab:sup-missing-sweep}
\scriptsize
\setlength{\tabcolsep}{2pt}
\begin{tabular*}{\columnwidth}{@{\extracolsep{\fill}}lccccc@{}}
\toprule
\textbf{Coverage regime} & \textbf{Pairs} & \textbf{COCA} & \textbf{Global/local} & \textbf{Fully local} & \textbf{Peer cov.}\\
\midrule
10\% missing & 59/66 & $\mathbf{0.829}$ & $0.741$ & $0.795$ & 100 / 100\%\\
20\% missing & 53/66 & $\mathbf{0.829}$ & $0.733$ & $0.781$ & 100 / 96--100\%\\
30\% missing & 46/66 & $\mathbf{0.817}$ & $0.720$ & $0.793$ & 96 / 91\%\\
40\% missing & 40/66 & $\mathbf{0.827}$ & $0.728$ & $0.791$ & 90 / 90\%\\
\midrule
Asymmetric env.\ (top-6) & 39/66 & $\mathbf{0.846}$ & $0.754$ & $0.797$ & 67 / 100\%\\
\bottomrule
\end{tabular*}
\end{table}

Across all missingness levels, COCA outperforms global typed-encoder sharing by $+0.089\text{--}0.098$ $R^2$ (3/3 seeds at every level) and exceeds fully local components by $+0.023\text{--}0.048$. Under asymmetric six-borough environmental coverage, COCA improves over fully local training by $+0.049$ (95\% CI $[+0.024,+0.074]$, 3/3 seeds) and reduces mean MAE across the 27 census-only boroughs by $17\%$ through shared census encoders.

\subsection{Repeated-split COCA robustness}
\label{sec:sup-repeated-hv}

Five additional 70/15/15 node splits were generated independently to evaluate sensitivity beyond the primary partition. Feature scaling, ownership-profile construction, and validation selection were repeated within each split, and test nodes were held out strictly for final evaluation after the selected configuration was rerun at the full budget. Each split result averages three matched initialization seeds; the split, rather than the training run, is the statistical unit. Profile option and sharing scope were selected separately within each split. In Table~\ref{tab:sup-repeated-hv-selection}, \texttt{attr} and \texttt{graph} denote attribute-only and graph-summary profiles.

\begin{table}[htbp]
\centering
\caption{Validation-selected HV sharing configuration in each independent split.}
\label{tab:sup-repeated-hv-selection}
\footnotesize
\begin{tabular}{lc}
\toprule
\textbf{Split seed} & \textbf{Profile/$C$}\\
\midrule
104729 & graph/8\\
130363 & attr/4\\
155921 & graph/16\\
181081 & graph/8\\
206369 & graph/8\\
\bottomrule
\end{tabular}
\end{table}

\begin{table*}[htbp]
\centering
\caption{Repeated-split COCA effects in test $R^2$. Confidence intervals bootstrap the five splits.}
\label{tab:sup-repeated-hv-effects}
\footnotesize
\setlength{\tabcolsep}{5pt}
\begin{tabular}{lccccc}
\toprule
\textbf{Contrast} & \textbf{Mean $\Delta$} & \textbf{Median $\Delta$} & \textbf{Split SD} & \textbf{Positive} & \textbf{Bootstrap 95\% CI}\\
\midrule
COCA $-$ component FedAvg & +0.244 & +0.237 & 0.026 & 5/5 & [+0.229, +0.268]\\
COCA $-$ global enc./local head & +0.109 & +0.114 & 0.010 & 5/5 & [+0.100, +0.115]\\
COCA $-$ fully local & +0.043 & +0.051 & 0.016 & 5/5 & [+0.028, +0.052]\\
\bottomrule
\end{tabular}
\end{table*}

Grouped/local COCA improves component FedAvg, global typed encoders with local heads, and fully local components in every split. The corresponding mean paired gains are $+0.244$, $+0.109$, and $+0.043$ test $R^2$, showing that the fixed-split factorial ordering is not driven by a single train/validation/test partition.

\begin{table}[htbp]
\centering
\caption{Borough-level COCA robustness across five splits. Positive gain is control MAE minus COCA MAE.}
\label{tab:sup-repeated-hv-clients}
\scriptsize
\setlength{\tabcolsep}{3pt}
\begin{tabular}{@{}lccc@{}}
\toprule
\textbf{Control} & \textbf{Mean improved} & \textbf{Median gain} & \textbf{Median size $\rho$}\\
\midrule
Component FedAvg & 98.2\% & +2.370 & $-0.332$\\
Global enc./local head & 94.5\% & +1.270 & +0.039\\
Fully local & 71.7\% & +0.342 & +0.098\\
\bottomrule
\end{tabular}
\end{table}

The borough-level effects are widespread: COCA improves 98.2\% of evaluated boroughs relative to component FedAvg, 94.5\% relative to global typed encoders with local heads, and 71.7\% relative to fully local components on average across splits. The median size--improvement correlations provide no evidence that the aggregate gains are driven only by large boroughs.

\subsection{Ownership transfer gap}

To verify structurally whether COCA aligns shared agency representations while permitting local fusion heads to specialize, we measure within-group parameter dispersion across active borough--agency pairs $\mathcal A=\{(k,m):a_{k,m}=1\}$. For a fixed assignment $c(k)$, let $\bar\theta_{c,m}$ and $\bar\phi_c$ denote the sample-weighted group centroids, and let $\bar\theta_{\mathrm{glob},m}$ and $\bar\phi_{\mathrm{glob}}$ denote the corresponding global centroids across all active clients. Assuming positive global dispersion denominators, normalized within-group dispersion is defined by
\begin{align}
\Delta_{\mathrm{enc}}
&=
\frac{\sum_{(k,m)\in\mathcal A}\left\|\theta_{k,m}-\bar{\theta}_{c(k),m}\right\|_2^2}{\sum_{(k,m)\in\mathcal A}\left\|\theta_{k,m}-\bar{\theta}_{\mathrm{glob},m}\right\|_2^2},\\
\Delta_{\mathrm{head}}
&=
\frac{\sum_{k=1}^{K}\left\|\phi_k-\bar{\phi}_{c(k)}\right\|_2^2}{\sum_{k=1}^{K}\left\|\phi_k-\bar{\phi}_{\mathrm{glob}}\right\|_2^2}.
\end{align}
Encoder and head ratios are interpreted within their own parameter spaces because the two components differ in dimension and role. Values below $1$ diagnose reduced within-group dispersion relative to global pooling rather than providing optimization bounds.

\section{External Adaptations and Sensitivity}
\label{sec:sup-external}

The main paper reports the principal Shenzhen and India V/H/HV results. This
section defines the recent-method adaptations, supplies additional external
baselines, and examines sensitivity to the India macroregion resolution.

\subsection{Regression adaptations of classification FGL methods}

Classification-oriented FGL methods cannot be applied unchanged to a
continuous-target, induced-spatial-subgraph benchmark. Table~\ref{tab:sup-proxy-contracts}
states the mechanism retained by each adapted baseline and the class-specific components
omitted under continuous regression.

\begin{table}[htbp]
\centering
\caption{Regression adaptations of classification-oriented FGL methods.}
\label{tab:sup-proxy-contracts}
\scriptsize
\begin{tabularx}{\columnwidth}{lXX}
\toprule
\textbf{Adapted method} & \textbf{Retained mechanism} & \textbf{Omitted class-specific module}\\
\midrule
FedSPA prior-HBDA & Feature-frequency bias aggregation of the common model & SFPD and posterior-FIM weighting\\
$S^2$FGL-FGMA & Local/global low--high frequency alignment & NLIR and reconstructed eigenspaces\\
FedTAD-DFKD & Local-to-global data-free distillation & Class-conditioned adversarial graph generator\\
\bottomrule
\end{tabularx}
\end{table}

All adapted baselines use the same GATv2 backbone, split, random initialization, local
optimizer, induced-subgraph visibility, and communication budget as
H-GeoFedGNN. Client-computed training risk or reliability scalars are allowed
only where required by each method's aggregation rule. No adapted baseline receives validation or
test outcomes during transfer, raw cross-client endpoints, or pooled node
features.

\subsection{Native classification verification of recent FGL methods}
\label{sec:sup-native-fgl}

Because FedSPA, $S^2$FGL, and FedTAD rely on class-conditioned mechanisms (class-wise homophily propagation and Fisher weighting, class-prototype spectral knowledge bases, and class-conditioned pseudo-graph generation) under complete client feature tables, Table~\ref{tab:sup-native-fgl} evaluates the authors' released native implementations (customized FLGo for FedSPA and $S^2$FGL; author-maintained OpenFGL for FedTAD) on a paired 33-borough London binary classification task defined by the train-split median prescription rate across three matched seeds. Within each method family, the native system, a matched-backbone FedAvg reference, and an OCA-II balanced group-sharing variant ($C{=}16$) share identical network architectures, initializations, induced subgraphs, and local-update budgets, with checkpoint rounds selected solely by validation accuracy.

\begin{table}[htbp]
\centering
\caption{Paired London classification accuracy (\%) using native author code versus matched-backbone FedAvg and OCA-II ($C{=}16$) over three seeds.}
\label{tab:sup-native-fgl}
\scriptsize
\setlength{\tabcolsep}{2.5pt}
\begin{tabularx}{\columnwidth}{@{}Xcccc@{}}
\toprule
\textbf{Author codebase} & \textbf{Native} & \textbf{FedAvg} & \textbf{OCA-II} & \textbf{OCA $-$ Native (seeds)}\\
\midrule
FedSPA (FLGo) & $71.95$ & $72.10$ & $\mathbf{76.05}$ & $+4.10$ (2/3)\\
$S^2$FGL (FLGo) & $83.52$ & $83.67$ & $\mathbf{84.43}$ & $+0.91$ (2/3, 1 tie)\\
FedTAD (OpenFGL) & $85.81$ & $86.57$ & $\mathbf{90.90}$ & $+5.10$ (3/3)\\
\bottomrule
\end{tabularx}
\end{table}

Under each codebase's native architecture and update schedule, OCA-II balanced group sharing achieves higher mean accuracy than both the native global method and matched-backbone FedAvg across all three families (and improves post-aggregation accuracy in 3/3 seeds for every family: $64.33{\to}75.76\%$, $81.67{\to}84.29\%$, and $82.24{\to}91.48\%$). Because three-seed paired confidence intervals on pre-aggregation accuracy cross zero, these results are interpreted as confirming that regression proxy adaptations do not drive OCA-II's competitiveness rather than claiming uniform statistical dominance over tuned classification systems.

\subsection{Additional external controls}

Table~\ref{tab:sup-external-controls} reports additional H and HV baselines complementing Table~5 of the main paper.

\begin{table}[htbp]
\centering
\caption{Additional external baselines and ablations (test $R^2$; three seeds).}
\label{tab:sup-external-controls}
\scriptsize
\setlength{\tabcolsep}{2.5pt}
\begin{tabular*}{\columnwidth}{@{\extracolsep{\fill}}lcc@{}}
\toprule
\textbf{Method} & \textbf{Shenzhen heat} & \textbf{India poverty}\\
\midrule
FedProx & $0.535\pm0.036$ & $0.607\pm0.046$\\
FedPer-style & $0.653\pm0.029$ & $0.553\pm0.037$\\
GCFL-style update clustering & $0.567\pm0.043$ & $0.533\pm0.087$\\
IFCA train-risk & $0.608\pm0.047$ & $0.571\pm0.083$\\
FedTAD-DFKD (adapted) & $0.502\pm0.020$ & $-0.026\pm0.230$\\
FedSPA prior-HBDA (adapted) & $0.532\pm0.049$ & $0.603\pm0.068$\\
$S^2$FGL-FGMA (adapted) & $0.542\pm0.020$ & $0.616\pm0.075$\\
Random exact-balanced & $0.652\pm0.022$ & $0.482\pm0.173$\\
Independent local GNNs & $0.626\pm0.009$ & $0.526\pm0.095$\\
HV grouped encoders/clustered heads & $0.416\pm0.016$ & $-0.046\pm0.014$\\
\bottomrule
\end{tabular*}
\end{table}

The external ordering is task dependent. FedPer-style is marginally higher
than H-GeoFedGNN in Shenzhen, while $S^2$FGL-FGMA and FedAvg are marginally
higher in India. In HV, grouped/local transfer is stronger in Shenzhen, whereas
global corresponding encoders with local heads are stronger in India. These results confirm that the ownership-conditioned interfaces transfer across spatial scales while optimal fusion and sharing scope depend on task structure.

\subsection{Spatial realization of transfer scope}
\label{sec:sup-transfer-maps}

\begin{figure*}[htbp]
    \centering
    \includegraphics[width=\textwidth]{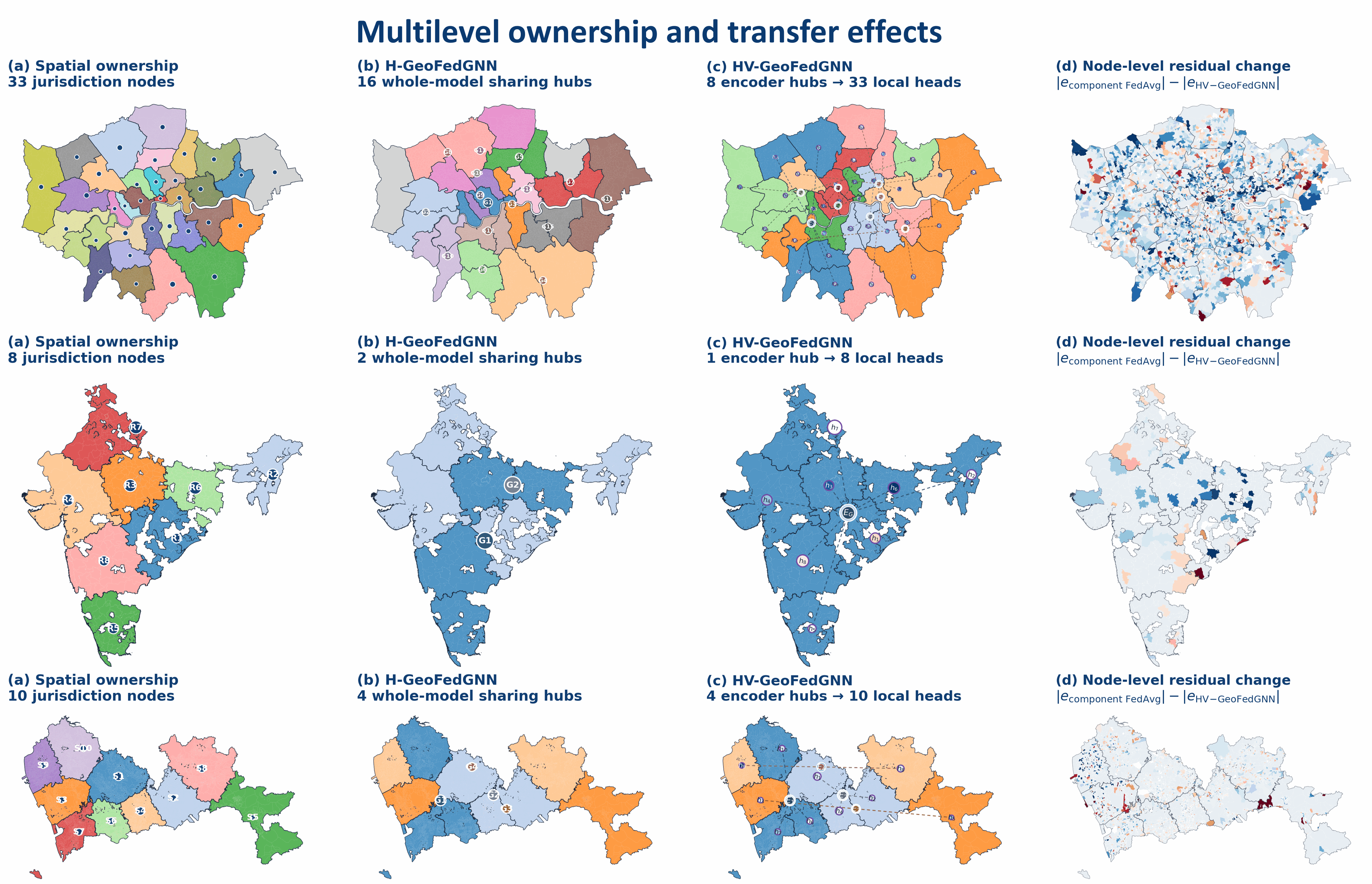}
    \caption{Multilevel ownership and transfer effects across London (top), India (middle), and Shenzhen (bottom). Columns show \textbf{(a)} spatial-unit ownership, \textbf{(b)} H-GeoFedGNN whole-model sharing groups, \textbf{(c)} HV-GeoFedGNN encoder-sharing groups with jurisdiction-local fusion heads, and \textbf{(d)} node-level absolute-error change $|e_{\mathrm{component\ FedAvg}}|-|e_{\mathrm{HV\text{-}GeoFedGNN}}|$, where positive values indicate lower error under HV-GeoFedGNN. Colours and circled labels in \textbf{(b)} and \textbf{(c)} denote sharing-group identities rather than physical server locations.}
    \label{fig:sup-transfer-effects}
\end{figure*}

Figure~\ref{fig:sup-transfer-effects} complements the aggregate metrics by visualizing how spatial ownership is translated into whole-model sharing in H and component-level sharing in HV across London, India, and Shenzhen. The H panels assign jurisdiction models to task-specific sharing groups, whereas the HV panels share corresponding agency encoders across selected groups while retaining one local fusion head per jurisdiction.

The maps expose two levels of transfer organization. H reduces independent jurisdiction models to a smaller number of whole-model sharing groups, whereas HV decouples encoder sharing from jurisdiction-specific fusion. The residual maps show that component-wise transfer changes prediction errors heterogeneously within each task, with both localized improvements and regressions. Together, these patterns support a common ownership-conditioned interface while confirming that the preferred jurisdiction scope remains task dependent.

\subsection{Boundary-relative transfer effects}
\label{sec:sup-boundary-hop}
\begin{figure*}[htbp]
    \centering
    \includegraphics[width=\textwidth]{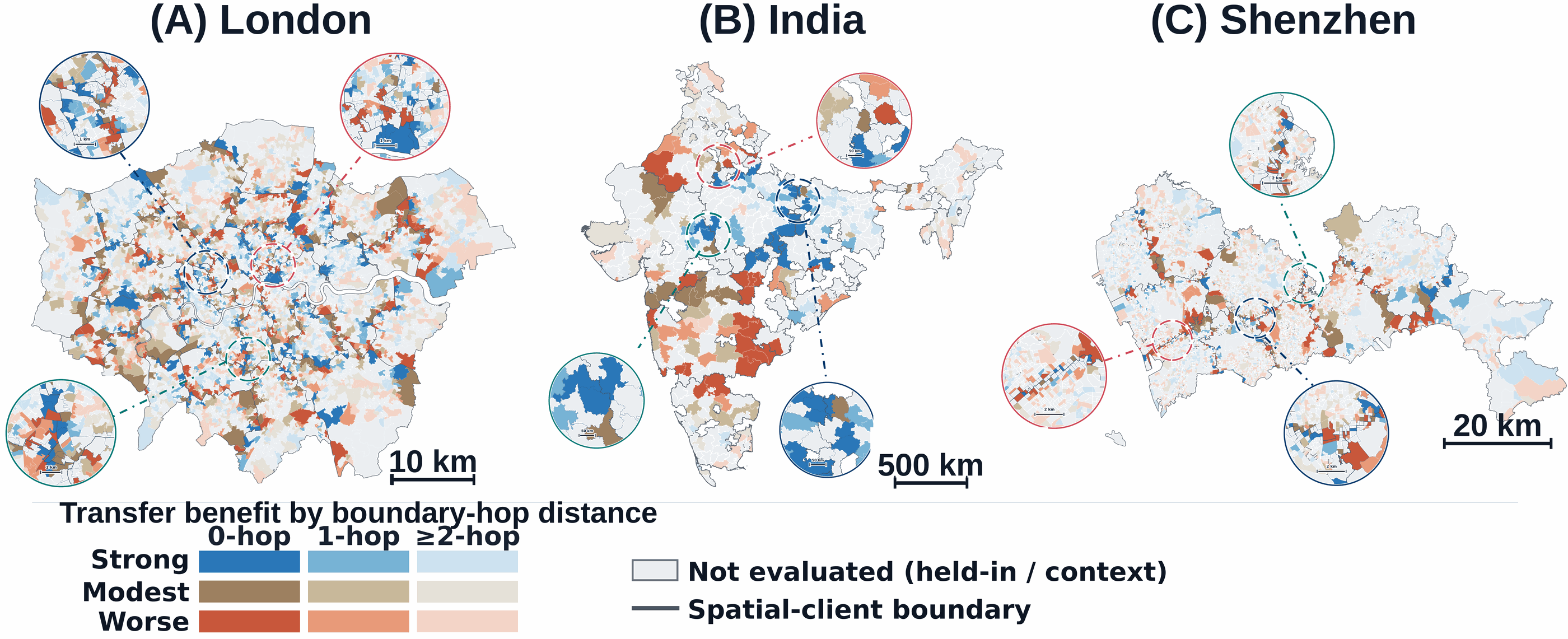}
    \caption{Boundary-relative HV residual changes in \textbf{(A)} London, \textbf{(B)} India, and \textbf{(C)} Shenzhen. Blue and red denote lower and higher absolute error than component FedAvg, respectively; shade intensity marks 0-, 1-, and $\geq2$-hop distance from client boundaries; grey polygons are unevaluated.}
    \label{fig:sup-boundary-transfer-effects}
\end{figure*}

Figure~\ref{fig:sup-boundary-transfer-effects} maps node-level HV error changes relative to component FedAvg across London, India, and Shenzhen, while Table~\ref{tab:sup-boundary-hop-effects} stratifies held-out nodes by within-client graph distance from a cross-client boundary. Positive values in Table~\ref{tab:sup-boundary-hop-effects} denote lower absolute error under HV-GeoFedGNN; fractions are computed within each matched seed and averaged across seeds.

\begin{table}[htbp]
\centering
\caption{Boundary-relative paired error effects. Absolute-error units are dataset-specific and are not compared across datasets.}
\label{tab:sup-boundary-hop-effects}
\footnotesize
\begin{tabular}{llcc}
\toprule
\textbf{Dataset} & \textbf{Hop} & \textbf{Mean $\Delta |e|$} & \textbf{Improved nodes}\\
\midrule
\multirow{3}{*}{London} & 0 & +2.267 & 66.8\%\\
 & 1 & +2.507 & 70.5\%\\
 & $\geq2$ & +2.455 & 70.4\%\\
\midrule
\multirow{3}{*}{Shenzhen} & 0 & +0.054 & 55.2\%\\
 & 1 & +0.170 & 58.5\%\\
 & $\geq2$ & +0.208 & 57.9\%\\
\midrule
\multirow{3}{*}{India} & 0 & +0.025 & 60.1\%\\
 & 1 & +0.021 & 60.3\%\\
 & $\geq2$ & +0.038 & 72.7\%\\
\bottomrule
\end{tabular}
\end{table}

Point estimates are positive at every hop depth in all three datasets, although seed-level confidence intervals cross zero for some Shenzhen and India distance bands. These results indicate that component-transfer gains propagate across both boundary and interior nodes within the transductive graph.

\subsection{India macroregion resolution}

\begin{table}[htbp]
\centering
\caption{India H sensitivity to target-blind macroregion count $K$ (three seeds, H20/LE2, validation-selected $C\in\{2,4\}$; main Table~5 fixes $C{=}4$ at $K{=}8$).}
\label{tab:sup-india-k-sensitivity}
\scriptsize
\setlength{\tabcolsep}{2pt}
\begin{tabular*}{\columnwidth}{@{\extracolsep{\fill}}lccc@{}}
\toprule
\textbf{Method} & \textbf{$K=6$} & \textbf{$K=8$} & \textbf{$K=10$}\\
\midrule
FedAvg & $0.591\pm0.102$ & $0.615\pm0.069$ & $0.597\pm0.035$\\
Independent local & $0.303\pm0.172$ & $0.591\pm0.034$ & $0.428\pm0.089$\\
FedSPA prior-HBDA & $0.575\pm0.087$ & $0.592\pm0.075$ & $0.530\pm0.079$\\
H-GeoFedGNN & $0.577\pm0.091$ & $0.622\pm0.093$ & $0.561\pm0.168$\\
\bottomrule
\end{tabular*}
\end{table}

\begin{figure}[htbp]
    \centering
    \includegraphics[width=0.92\columnwidth]{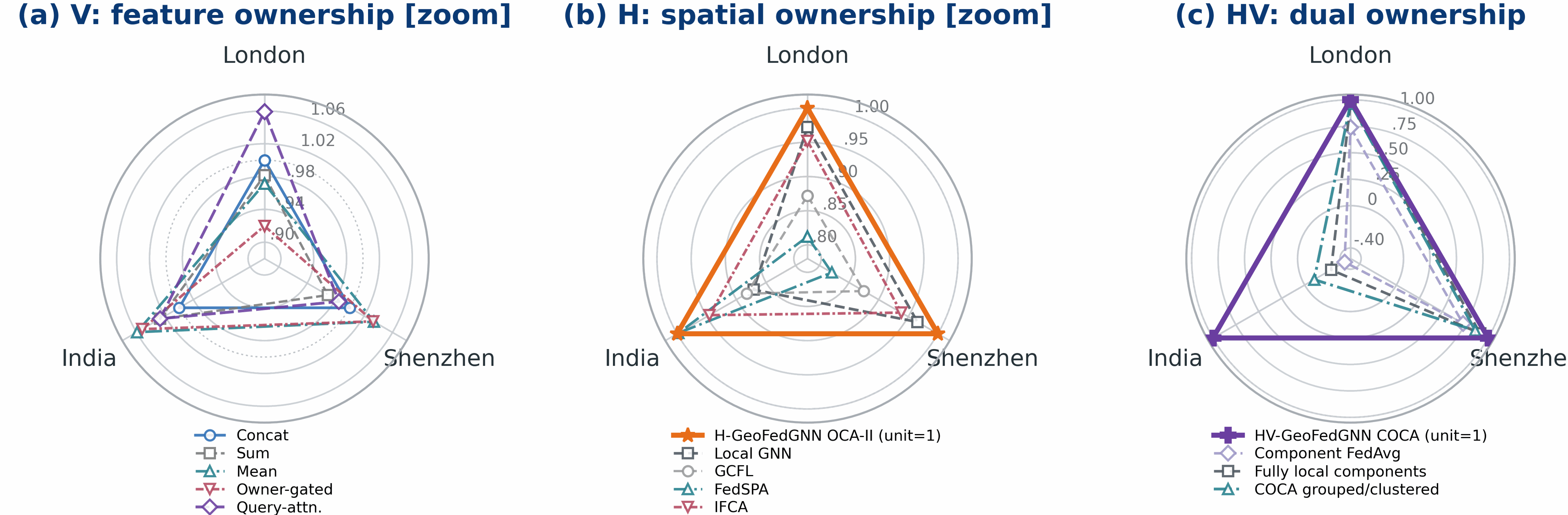}
    \caption{Cross-task relative performance summary across London, India, and Shenzhen. The V panel compares the five fusion operators; the H and HV panels normalize each task to H-GeoFedGNN (OCA-II) and HV-GeoFedGNN (grouped/local COCA), respectively (unit $=1$).}
    \label{fig:sup-radar-comparison}
\end{figure}

This sensitivity analysis uses the H20/LE2 schedule across three seeds with the same target-blind covariate representation. H-GeoFedGNN is strongest at $K=8$, whereas FedAvg achieves slightly higher means at $K=6$ and $K=10$, reflecting substantial variance across small client counts. The eight-macroregion partition is selected prior to training to ensure balanced client support and moderate cross-region edge cut (Subsection~\ref{sec:sup-client-support}). Figure~\ref{fig:sup-radar-comparison} summarizes normalized cross-task V, H, and HV relative profiles across London, India, and Shenzhen.

\section{Implementation and Reproducibility}
\label{sec:sup-provenance}

\subsection{Configuration-driven implementation}

The GeoFedGNN implementation accepts node attributes, graph edges or polygons, targets and masks, feature-owner mappings, spatial-owner identifiers, a V/H/HV regime, and a training configuration. It records the full experimental configuration, ownership and split definitions, run-level predictions, metrics, and figure inputs. The pipeline evaluates federated learning algorithms on a single workstation or cluster rather than acting as a production distributed deployment system; operational deployment would additionally require distributed orchestration and an explicit cryptographic transport layer.

\subsection{Reproducibility and determinism}

All reported results are generated from deterministic configuration files specifying the dataset, ownership partition, training schedule, random seeds, and validation-selection rule, from which main-paper tables, figures, paired contrasts, and diagnostics are computed directly. All three tasks are constructed from publicly documented administrative, census, and remote-sensing sources using deterministic, target-blind preprocessing as specified in Sections~S1--S3. Re-running the London V, H, and HV experiments alongside their architecture-matched centralized references reproduced every reported value within a $0.005$ test-$R^2$ tolerance (maximum absolute difference $7.75\times10^{-7}$).

\paragraph{Code and benchmark availability.} Configuration schemas, fixed splits, deterministic ownership constructors, London ownership mappings, training and evaluation code, and the GeoFedGNN Python package are available at \url{https://github.com/MinweiZhao/GeoFedGNN}.

\section{Privacy Exposure and Protected Aggregation}
\label{sec:sup-privacy-audit}

\begin{figure*}[t]
    \centering
    \includegraphics[width=\textwidth]{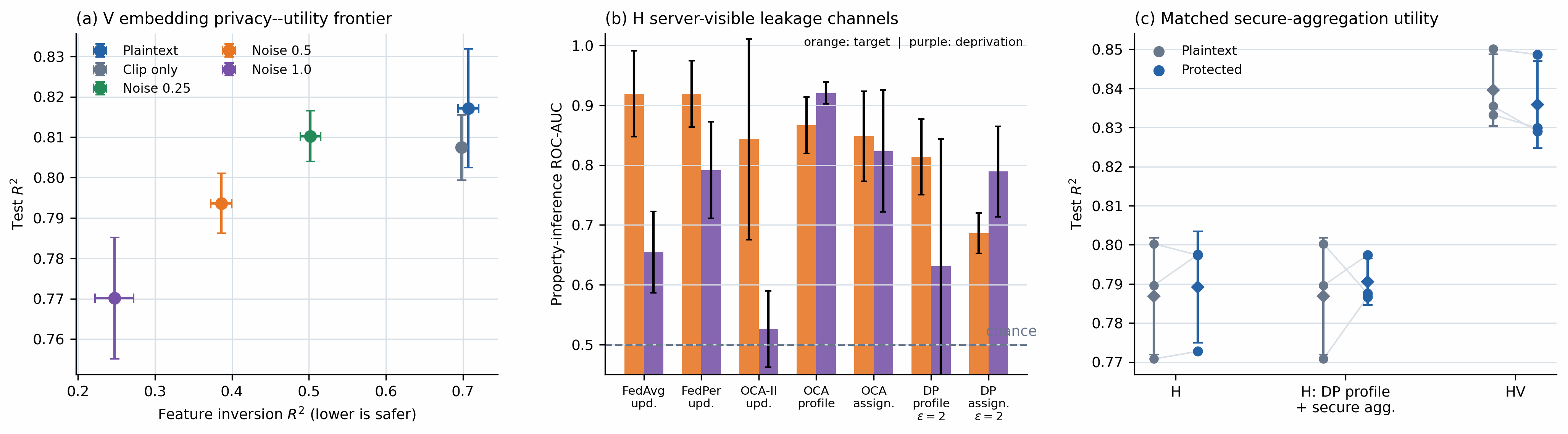}
    \caption{London communication-interface exposure and protection trade-offs. \textbf{(a)} V feature
    reconstruction and utility under embedding perturbation. \textbf{(b)}
    H client-property inference from updates and OCA metadata; the dashed line
    denotes chance. \textbf{(c)} Identical-seed utility before and after
    protected aggregation. Lower attack scores are preferable.}
    \label{fig:sup-privacy-audit}
\end{figure*}

\begin{table*}[t]
\centering
\caption{Empirical interface exposure and privacy--utility trade-offs on London. Paired $\Delta R^2$ is measured relative to the corresponding unprotected run.}
\label{tab:sup-privacy-protection}
\footnotesize
\begin{tabular*}{\textwidth}{@{\extracolsep{\fill}}llccc@{}}
\toprule
\textbf{Regime} & \textbf{Interface or protection} &
\textbf{Attack metric} & \textbf{Observed value} &
\textbf{Paired $\Delta R^2$}\\
\midrule
V & Plain owner embeddings &
Feature-inversion $R^2$ & $0.707\pm0.014$ & --\\
V & Clip + Gaussian noise $0.25$ &
Feature-inversion $R^2$ & $0.502\pm0.013$ & $-0.0069$\\
\midrule
H & OCA attribute profile &
Target/deprivation AUC & $0.866/0.920$ & --\\
H & Conditional-DP profile, $\epsilon=2$ &
Target/deprivation AUC & $0.814/0.631$ & $+0.0015$\\
H & Conditional-DP profile + grouped masks &
Individual update hidden & -- & $+0.0037$\\
\midrule
HV & Grouped typed encoders &
Owner-1 target/feature AUC & $0.787/0.793$ & --\\
HV & Grouped masks &
Individual update hidden & -- & $-0.0037$\\
\bottomrule
\end{tabular*}
\end{table*}

Federation limits raw-data movement but does not by itself make transferred representations private. Privacy exposure and lightweight protections are evaluated on matched London runs across the communication interfaces in Table~\ref{tab:sup-visibility}. These experiments quantify interface-specific exposure and privacy--utility trade-offs independently of the primary predictive comparisons.

\subsection{Threat model and attack protocol}
\label{sec:sup-privacy-threat}

The threat model assumes an honest-but-curious coordinating server that follows the
specified protocol while analyzing every object it legitimately receives. In V,
the fusion server observes per-owner node embeddings and supervised embedding
gradients but not raw owner feature blocks. In H, the aggregation server
observes client model updates and, for OCA-II, the released ownership profiles
and assignments. In HV, it observes typed agency-encoder updates and
owner-presence masks, but not local feature blocks, node records, or induced
topology.

For V, a Ridge decoder is fitted using auxiliary raw-feature/embedding pairs
from the main training partition and evaluated on held-out standardized owner
features. Five model seeds share the same data split and attack protocol, with random-pairing and identity-mapping baselines calibrating the reconstruction bounds. For H,
logistic classifiers test whether a borough has above-median target or deprivation burden from
model updates, OCA profiles, or assignments using
leave-one-borough-out evaluation over 33 boroughs, so rounds from one borough
never appear in both attack training and testing. The HV evaluation applies the
same grouped protocol separately to each transmitted owner-typed update.

V membership inference is not treated as an informative server attack because
the fusion/label server already constructs the supervised mask. Attacks requiring per-node losses, predictions, raw boundary endpoints, or
cross-client boundary embeddings are likewise excluded because none of these objects are released under the
strict induced-subgraph H/HV protocol. Malicious clients, poisoning, Byzantine
aggregation, traffic analysis, endpoint compromise, and side channels remain
outside the present threat model.

\subsection{Observed exposure and empirical protection}
\label{sec:sup-privacy-results}

Figure~\ref{fig:sup-privacy-audit}a shows that transmitted V embeddings retain
reconstructive signal: the plaintext feature-inversion $R^2$ is
$0.707\pm0.014$. Clipping each embedding at the training-embedding-norm
95th percentile and adding Gaussian noise with multiplier $0.25$ reduces this
value to $0.502\pm0.013$, in the same direction for all five model seeds. The
matched utility change is $-0.0069$ test $R^2$. Stronger multipliers of $0.5$
and $1.0$ reduce inversion to $0.386\pm0.014$ and $0.247\pm0.025$, with
utility changes of $-0.0236$ and $-0.0470$, respectively. Randomly paired controls yield negative $R^2$, whereas an unconstrained identity mapping exceeds $0.9999$, confirming well-calibrated reconstruction bounds.
This perturbation acts as an empirical embedding bottleneck rather than formal differential
privacy, as graph-dependent sensitivity and multi-round composition remain unbounded.

Figure~\ref{fig:sup-privacy-audit}b separates ordinary update leakage from the
additional OCA metadata channel. Target-burden AUC is $0.919\pm0.072$ for
FedAvg updates, $0.919\pm0.056$ for FedPer-style shared-body updates, and
$0.843\pm0.168$ for OCA-II complete updates. The OCA attribute profile exposes
target/deprivation AUCs of $0.866\pm0.047$ and $0.920\pm0.018$, while its
assignment exposes $0.848\pm0.075$ and $0.824\pm0.102$. Hence update leakage
is not specific to OCA-II, but OCA-II introduces a distinct profile and
assignment surface.

For the bounded attribute-mean profile, a one-shot
analytic Gaussian mechanism ($\epsilon=2$, $\delta=10^{-5}$) lowers
the target and deprivation profile AUCs to $0.814\pm0.063$ and
$0.631\pm0.213$. The guarantee is conditional on replacement of one
train-visible, already transformed record within a fixed borough; graph
statistics, preprocessing, and subsequent model updates are outside its
accounting. Several boroughs contain only three or four train-visible nodes,
so the worst-case sensitivity and uncertainty remain substantial.

Typed HV updates also retain client-property signal. Under component FedAvg,
owner-0 target/feature AUCs are $0.799/0.495$, and owner-1 AUCs are
$0.907/0.924$. With global typed encoders and local heads they are
$0.799/0.547$ and $0.890/0.852$; with grouped encoders and local heads they
are $0.749/0.589$ and $0.787/0.793$. COCA therefore organizes transfer
eligibility but is not itself a privacy mechanism.

\subsection{Protected aggregation and cryptographic cost}
\label{sec:sup-privacy-aggregation}

Complete H and HV training is also evaluated under a fixed-point pairwise-mask aggregation
protocol that hides individual uploads from a non-colluding coordinator while
preserving the weighted group sum. H OCA-II groups contain two or three
boroughs; grouped HV encoder sets contain four or five. The protected H and HV
runs change matched test $R^2$ by $+0.0023$ and $-0.0037$, respectively; the
combination of the conditional-DP OCA profile and masked H aggregation changes
it by $+0.0037$ (Figure~\ref{fig:sup-privacy-audit}c). Full-training
aggregation has maximum relative $\ell_2$ error $3.03\times10^{-6}$, and the
integer representation doubles float32 upload bytes.

\begin{table}[!htbp]
\centering
\caption{CKKS homomorphic-aggregation benchmark on real London update vectors (50 repetitions; Enc., Agg., and Dec.\ times in seconds). The coordinating server is assumed not to hold the trustee's secret key.}
\label{tab:sup-crypto-cost}
\scriptsize
\setlength{\tabcolsep}{1.5pt}
\begin{tabular*}{\columnwidth}{@{\extracolsep{\fill}}lrrrrrrr@{}}
\toprule
\textbf{Update} & \textbf{Len.} & \textbf{Grp.} &
\textbf{Enc.} & \textbf{Agg.} & \textbf{Dec.} &
\textbf{Upl.} & \textbf{Rel.\ $\ell_2$}\\
\midrule
H complete & 57,089 & 3 & 0.195 & 0.040 & 0.014 &
$20.5\times$ & $2.3\mathrm{e}{-7}$\\
HV owner-0 & 28,608 & 5 & 0.200 & 0.033 & 0.007 &
$20.5\times$ & $2.6\mathrm{e}{-7}$\\
HV typed pair & 74,368 & 5 & 0.453 & 0.092 & 0.019 &
$21.4\times$ & $2.5\mathrm{e}{-7}$\\
\bottomrule
\end{tabular*}
\end{table}

This pairwise-mask evaluation verifies fixed-point numerical stability across full training trajectories under static group membership without client dropout; in two-client H groups, hiding individual updates additionally assumes non-collusion between the server and the peer client, as cryptographic masking cannot enlarge an anonymity set beyond the selected sharing group.

Table~\ref{tab:sup-crypto-cost} benchmarks CKKS encryption overhead on real transmitted update vectors across 50 repetitions, demonstrating numerical feasibility alongside a $20\text{--}21\times$ ciphertext-upload expansion. This benchmark evaluates single-trustee homomorphic aggregation rather than multi-party threshold key management, assuming the coordinating server does not hold the decryption key.

\subsection{Scope of the privacy analysis}
\label{sec:sup-privacy-provenance}

The analyses consider an honest-but-curious server and the transmitted objects defined in Table~\ref{tab:sup-visibility}. They quantify specific reconstruction and client-property inference risks and the effects of selected protections, but do not establish end-to-end privacy for the complete system.

\end{document}